\documentclass[letterpaper]{article} % DO NOT CHANGE THIS
\usepackage{aaai2027}  % DO NOT CHANGE THIS
\usepackage[hyphens]{url}  % DO NOT CHANGE THIS
\usepackage{graphicx} % DO NOT CHANGE THIS
\usepackage{natbib}  % DO NOT CHANGE THIS AND DO NOT ADD ANY OPTIONS TO IT
\usepackage{caption} % DO NOT CHANGE THIS AND DO NOT ADD ANY OPTIONS TO IT
\usepackage{algorithm}
\usepackage{algorithmic}
\usepackage{amsmath,amsfonts}
\usepackage{newfloat}
\usepackage{listings}
\DeclareCaptionStyle{ruled}{labelfont=normalfont,labelsep=colon,strut=off} % DO NOT CHANGE THIS
\floatstyle{ruled}
\newfloat{listing}{tb}{lst}{}
\floatname{listing}{Listing}

\usepackage{booktabs}
\usepackage{bm}
\usepackage{multirow}
\usepackage{makecell}
\usepackage{tabularx}
\title{Forget-Set-Free Offline Reinforcement Unlearning via Reducing Reward-Conditional Correlation}
\author{Fangwei Ye,
    Huanghui Zhang\corresponding
}
\affiliations{
    Nanjing University of Aeronautics and Astronautics, China\\
    fangweiye@nuaa.edu.cn, slowdive500@nuaa.edu.cn 
}

\begin{document}

\maketitle

\begin{abstract}
Offline reinforcement unlearning (RU) aims to eliminate the influence of specified data from a trained model. A standard approach of reinforcement unlearning is to train an unlearned model that approximates the behavior of a retrained-from-scratch model by using only retained data. Existing unlearning methods typically require access to the data to be forgotten, which may not be available to the unlearning method. As such, we propose the Reward-Conditional Correlation-Reduction Unlearning (RCCRU) method, a forget-set-free offline RU method that only accesses retained data during unlearning. RCCRU first reduces correlations between the predictions of the unlearning and original models to weaken the knowledge inherited from full-data training. The correlation reduction is conditioning on immediate rewards to focus on long-term return evaluations. It then finetunes on retained data to reinforce retain-set knowledge, thereby indirectly mitigating forget-set influence. Experiments across multiple benchmarks demonstrate that RCCRU reduces the privacy auditing gap by 16.9\% and policy distance by 15.0\% over the forget-set-free baseline, while surprisingly outperforming existing offline RU methods requiring forget-set access across multiple tasks. RCCRU is 12 $\times$ faster in wall-clock time compared to the retraining from scratch when achieving the target performance metric.

\end{abstract}

\begin{links}
    \hangindent=0pt\relax
    \def\UrlBreakPenalty{10000}\def\UrlBigBreakPenalty{10000}
    \link{Code}{https://github.com/IISP-NUAA/Forget-set-free-offline-RU}
 \end{links}

\section{Introduction}

Reinforcement learning (RL) trains an agent to maximize cumulative rewards through interactions with an environment \cite{sutton1998reinforcement}. Offline RL (or Batch RL) instead learns a policy exclusively from a pre-collected dataset, without further environment interaction during training \cite{Levine2020}. This paradigm is particularly valuable when online exploration is costly or unsafe, such as in robotics and healthcare. However, its strong dependence on static demonstrations also makes the resulting model sensitive to privacy leakage \cite{sharma2025preserving,Gong2025a}. This concern motivates mechanisms that can remove the influence of selected training data after training.

Machine unlearning (MU) \cite{Cao2015} seeks to remove the influence of specified training data from a learned model.  Given a dataset divided into a forget-set, containing the samples to be removed, and a retain-set containing the remaining samples, retraining from scratch on the retain set provides a natural reference for successful unlearning. However, the process of retraining is often time-consuming and costly. MU therefore aims to efficiently approximate the behavior of this retrained model. MU has been extensively studied in supervised learning tasks and has achieved promising results \cite{fan2024salun}. However, in settings that involve complex interactions and complicated data influence, such as large language model unlearning \cite{Liu2025} and reinforcement unlearning \cite{Ye2025}, tailored designs and adaptions for MU methods are still required.

Reinforcement unlearning(RU), first proposed in \cite{Ye2025},  extends MU to the removal of transitions or environments influence from RL models. RU can be divided into online RL and offline RL, based on the paradigms used in training models. Existing online RU methods require further interaction with, or control over, the forget environment \cite{Ye2025,nguyen-tang2026exact}, whereas offline RU methods manipulate the recorded rewards or predictions associated with forget trajectories \cite{Gong2025}. These operations become infeasible in cases that forget data is inaccessible. As such, we study the \textit{forget-set-free offline reinforcement unlearning} problem: given an offline RL model trained on both forget-set and retain-set, an RU method can only access this model and the retain-set, to approximate a model that is fully retrained only on the retain-set. Neither the forget-set nor auxiliary information derived from them is available during unlearning.

These restrictions pose a key challenge for offline reinforcement unlearning. As identifying the precise influence of certain transitions in training on the model's behavior is already a difficult task, the absence of forget-set makes unlearning further challenging. Furthermore, prior RU methods operate via instance-level input-manipulations on the forget side (i.e., modifying rewards or next states for each transitions belong to the forget-set or environment), how this can be adapted to the retain side without compromising the model's utility, is a question remains unknown.

To address this challenge, we propose Reward-Conditional Correlation Reduction Unlearning (RCCRU). Our design is inspired by the fact that the original model obtained by full-data training, is carrying influences of both forget-set and retain-set. Therefore, instead of constructing surrogate targets for transition instances, mitigation of such influences can be implemented by weakening the prediction patterns of models that inherited from full-data training. As such, for every batch sampled from the retain-set, RCCRU reduces the batch-level correlation between the predictions of unlearning and original models, and the correlation reduction is conditioning on immediate rewards to focus on long-term return evaluations. It then applies the original offline RL objectives to finetune the unlearning model, to reinforce retain-set knowledge.

We summarize our contributions as follows:
\begin{itemize}
    \item We introduce the problem of forget-set-free offline reinforcement unlearning, where unlearning is conducted without access to forget-set transitions.   
    
    \item We propose RCCRU, an unlearning method for the problem above. RCCRU mitigates the forget-set influence via a combination of reward-conditional correlation reduction and finetuning.  
    
    \item We evaluate the effectiveness of RCCRU via experiments on three benchmarks. RCCRU improves upon the forget-set-free baseline in alignment, privacy and utility metrics, and outperforms existing offline RU methods that require forget-set access in multiple settings. 
\end{itemize}

\section{Related Work}

\paragraph{Machine Unlearning.}
Machine unlearning (MU) aims to remove the influence of specified training data from a learned model in response to privacy, security, or data-deletion requirements \cite{Cao2015}. Early studies primarily investigate \textit{exact unlearning}, which ensures equivalence to a model retrained without the forget-set \cite{Cao2015,Bourtoule2021}. However, exact methods often require training-time modifications, additional storage, or specific model structures, which limits their applicability to already-trained models. Approximate unlearning instead seeks to produce a model whose behavior is close to that of the retrained reference model. We provide a broader review of approximate MU methods in Appendix~\ref{app:related}. Our work follows the post-hoc approximate setting.

Recent studies have further considered unlearning under restricted data access, including \textit{retain-set-free} \cite{cheng2026remainingdatafree, foster2025an}, \textit{zero-shot} \cite{Chundawat2023a, Wang2025a, Zhang2025}, and \textit{forget-set-free} settings \cite{khalil25, newatia2026mitigating}. Particularly relevant to our setting, CoUn \cite{khalil25} uses contrastive learning on retained data to perturb learned representations, while RELOAD \cite{newatia2026mitigating} performs selective parameter re-initialization using aggregate gradients recorded during original training. However, their mechanisms are not directly applicable to our setting: CoUn relies on class semantics to define representation similarity and supervised clusters, for which offline RL transitions have no direct counterpart. RELOAD requires auxiliary gradient statistics retained from original training, which are unavailable under our post-hoc setting.

\paragraph{Reinforcement Unlearning.}
Privacy in offline RL has been studied through differential privacy \cite{Qiao2023,sharma2025preserving}, dataset auditing \cite{Du2024}, and privacy-preserving data synthesis \cite{Gong2025a}. These approaches reduce information leakage during training or data release, but do not address post-hoc requests to remove the influence of samples from a trained policy.

Reinforcement unlearning was first studied in the online RL setting, where existing methods require interaction with, or control over, the forget environment \cite{Ye2025}. Subsequent work formulates exact online RU through stability-based analyses and efficient update procedures \cite{nguyen-tang2026exact}. Such assumptions are generally unsuitable for offline unlearning, where further environment interaction is unavailable. TrajDeleter \cite{Gong2025} studies offline RU by first disrupting value estimates associated with forget trajectories and then restoring retained utility through distillation on the remaining data. Safe-RULE \cite{Jiang2026} narrows the focus to unlearning in offline safe RL, and adjusts value and cost evaluations on the forget-set based on certain thresholds. However, they require direct access to and modification of the forget set. In contrast, we study post-hoc offline RU where only the original model and retain-set are available, while the forget-set and any information derived from it are inaccessible.

Some recent works also use the term reinforcement unlearning for methods that employ RL algorithms to optimize unlearning in general machine learning models \cite{zaradoukas2026reinforcement,zhang2025rule,Vysotskyi2026}. These works are orthogonal to our focus, which studies unlearning on an offline RL model.

\section{Problem Formulation}

\subsection{Offline Reinforcement Learning}

We consider an infinite-horizon discounted Markov decision process (MDP) \cite{Kaelbling1996}
$\mathcal{M}=(\mathcal{S},\mathcal{A},P,R)$, where
$\mathcal{S}$ and $\mathcal{A}$ denote the state and action spaces,
$P(\bm{s}'\mid\bm{s},\bm{a})$ is the transition kernel,
$R(\cdot|\bm{s},\bm{a})$ specifies the reward distribution. 
$\gamma\in[0,1)$ is the discount factor that characterizes the effect of future reward on current state's value. A policy
$\pi:\mathcal{S}\rightarrow\Delta(\mathcal{A})$ maps each state to a
distribution over actions, where $\pi(\bm{a}\mid\bm{s})$ denotes the
probability density or probability of selecting action $\bm{a}$ at
state $\bm{s}$. An interaction between the policy and environment will produce a transition
$x=(\bm{s},\bm{a},r,\bm{s}^\prime)$

The state-action value function (or $Q$-function) of a policy $\pi$ measures the expected discounted return obtained after taking action $\bm{a}$ at state
$\bm{s}$ and subsequently following $\pi$:
$$
	Q^\pi(\bm{s},\bm{a})=	
	\mathbb{E}_{\pi,P,R}
	\left[
	\sum_{t=0}^{\infty}\gamma^t r_t
	\middle|
	\bm{s}_0=\bm{s},\bm{a}_0=\bm{a}
	\right] \text{,}
$$
the value function $V^\pi(\bm{s})$ of $\pi$ at state $\bm{s}$ can be defined similarly:
	$$
	V^\pi(\bm{s}) = \mathbb{E}_{\bm{a}\sim \pi(\cdot|\bm{s})}[Q^\pi(\bm{s},\bm{a})]\text{.}
	$$
	
In actor-critic methods, such as Soft Actor-Critic (SAC) \cite{Haarnoja2018a}, the policy and $Q$-function are parameterized by an actor $\pi_\theta$ and a critic $Q_\phi$. The critic estimates the returns of state-action pairs and provides signals for optimizing the actor. The critic is typically updated by fitting its predicted value to a constructed Bellman target $y(\bm{s}^\prime, r) = r + \gamma V_\phi(\bm{s}^\prime)$, in which $V_\phi$ denotes the value function explicitly maintained or implicitly induced by the model. In this paper, we consider models built with the actor-critic architecture, as $M=(\pi_\theta,Q_\phi)$. When multiple models are involved, we use subscripts to distinguish them.

Offline RL trains such a model from a fixed dataset
$D=\{x_i\}_{i=1}^{N}$ collected by 
behavior policies, without further interaction with the environment
during optimization \cite{Levine2020}. The training procedure
repeatedly samples transitions from $D$ to update the actor and critic. A detailed introduction of offline RL algorithms can be found in \cite{Prudencio2023}.

\subsection{Forget-Set-Free Offline Reinforcement Unlearning Problem}

We consider an unlearning request issued after an offline RL model has been trained on a static dataset $D$. Let $D_f$ denote the forget-set containing the transitions whose influence should be removed, and let $D_r=D\backslash D_f$ denote the retain-set. We assume that once the unlearning request is made, $D_f$ is no longer available to the model owner. Moreover, no auxiliary information derived from $D_f$, such as pre-computed gradients or cached model outputs upon it and previous checkpoints, can be utilized during unlearning. Additional interaction with environments is also prohibited.

Consider an offline RL algorithm $\mathcal{L}$ that maps a dataset to a model. The original model trained on the complete dataset is denoted by $M_\mathrm{ori}=(\pi_{\mathrm{ori}},Q_{\mathrm{ori}})=\mathcal{L}(D)$, while the reference model retrained exclusively on $D_r$ is denoted by $M_\mathrm{ref}=(\pi_{\mathrm{ref}},Q_{\mathrm{ref}})=\mathcal{L}(D_r)$. Given the original model and the retain-set, an unlearning algorithm $\mathcal{U}$ produces the unlearning model as: $M_\mathrm{un}=(\pi_{\mathrm{un}},Q_{\mathrm{un}})=\mathcal{U}(M_\mathrm{ori},D_r)$.

The goal of unlearning is to make $M_\mathrm{un}$ approximates the reference $M_\mathrm{ref}$. Using $\operatorname{dist}(\cdot,\cdot)$ as an abstraction of the distance between models, this objective is expressed as:
\begin{equation}
	\min \operatorname{dist}(M_\mathrm{un},M_\mathrm{ref}).
\end{equation}
The unlearning process is conducted under a limited optimization budget (e.g., $0.5\%$ of the epochs used in training $M_\mathrm{ori}$), under which retraining a model on $D_r$ is generally infeasible. Importantly, $M_\mathrm{ref}$ is inaccessible to $\mathcal{U}$ during unlearning and is constructed only for evaluation.

In practice, the objective $\operatorname{dist}(M_\mathrm{un},M_\mathrm{ref})$ is evaluated from three aspects: policy alignment, privacy auditing, and rollout performance.

\section{The RCCRU Method}

\begin{figure*}[htbp!]
	\centering
	\includegraphics[width=1.0\textwidth]{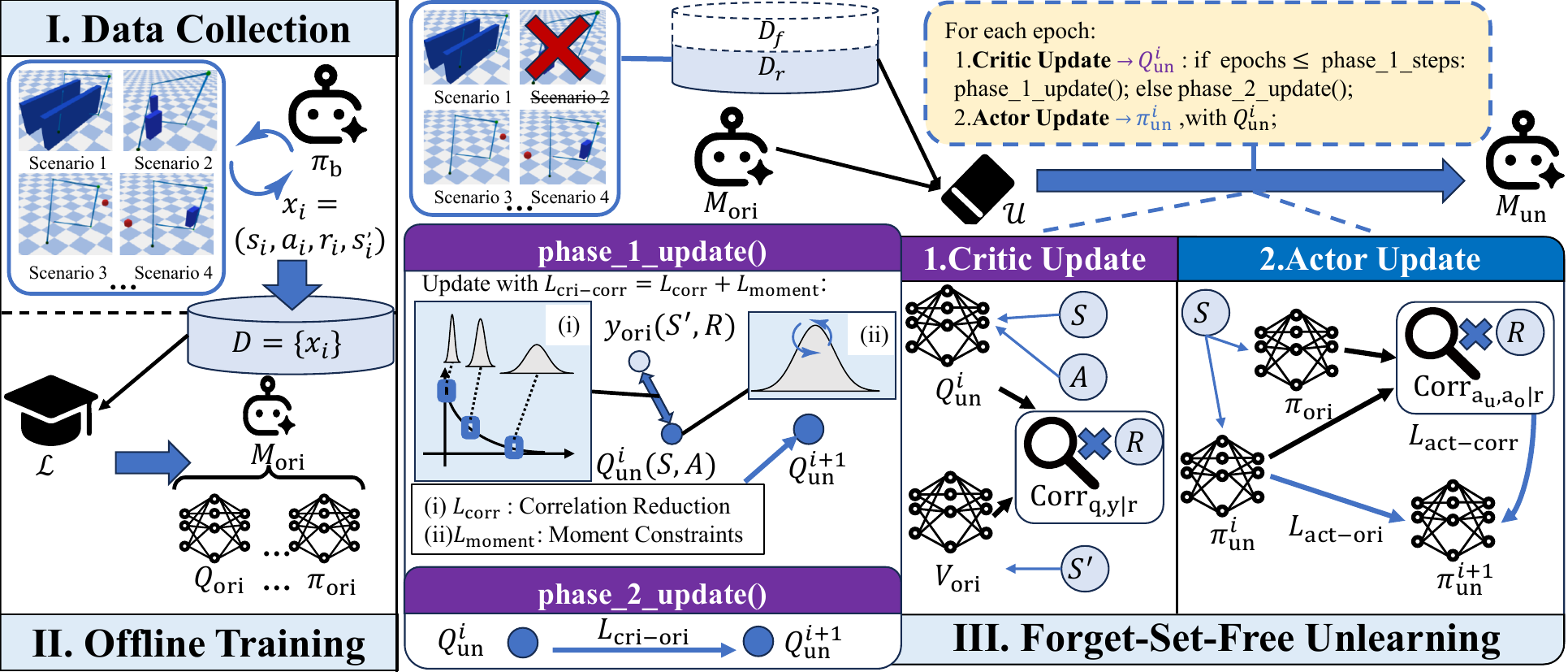}%
	\centering
	\caption{An illustration of Forget-Set-Free Offline RU pipeline and the proposed RCCRU method. Based on retain-set, RCCRU reduces the reward-conditional correlation between predictions of the unlearning and original models. Coupled with original loss function $L_\mathrm{cri-ori}$ and $L_\mathrm{act-ori}$ from base RL algorithm $\mathcal{L}$, RCCRU optimizes the critic network $Q_\mathrm{un}$ with a two-stage strategy (colored in purple), whereas the policy network is updated in an interleaved manner (colored in blue).}
	\label{fig: RCCRU-framework}
\end{figure*}

\subsection{Limitations of Instance-Level Unlearning Targets}
\label{sec:motivation}

We are motivated by the misalignment between models produced by current RU approaches and full retraining. Consider $D = D_f\cup D_r$ that composed of transitions ${x = (\bm{s}, \bm{a}, r, \bm{s}^\prime)}$. Existing RU methods commonly induce forgetting by imposing handcrafted objectives on the forget side. Random Reward (Rnd. Rew.) replaces the recorded rewards in $D_f$ with random values sampled from retain-set, Negative Reward (Neg. Rew.) reverses their reward signals, and TrajDeleter \cite{Gong2025} combines reward-based disruption on $D_f$ with subsequent recovery on $D_r$. Online RU \cite{Ye2025} considers modifying the transition dynamics of the forget environment, or using sub-optimal interaction records to update model. Although implemented differently, these methods share the intuition that forgetting can be induced by degrading the model's learned responses to the forget data or environments, and the degradation are conducted via instance-level input-manipulations.
 
However, such degradation may not approximate the model retrained without $D_f$. As shown in
Table~\ref{tab:finetune is effective}, Finetuning, which only continues the original offline RL optimization on $D_r$, achieves smaller policy distances to $M_{\mathrm{ref}}$ than methods that directly manipulate $D_f$. Direct access to the forget set therefore does not necessarily provide a better update direction toward the retrained model.

\begin{table}[htbp]
	\centering
	\small{
	\begin{tabular}{@{}lcccc@{}}
		\toprule
		\makecell[l]{Benchmark \\ Metric}
		& \makecell[c]{Rnd. \\ Rew.}
		& \makecell[c]{Neg. \\ Rew.}
		& \makecell[c]{Traj \\ Deleter}
		& Finetune \\
		\midrule

		P-env-\textcircled{1}-Policy
		& 1.29
		& 1.25
		& 1.15
		& 1.00 \\
		\midrule

		H-traj-Policy
		& 1.02
		& 1.17
		& 1.14
		& 1.00 \\
		
		\bottomrule
	\end{tabular}
}
	\caption{Finetune-normalized average policy distances on $D_f$ in two unlearning tasks.}
	\label{tab:finetune is effective}
\end{table}

This counter-intuitive observation resembles the \textit{missing-target} problem identified in \cite{Georgiev2025}: targeted unlearning approaches such as gradient ascent can increase the loss of a forget sample, but cannot determine the counterfactual loss that a retrained model would assign to that sample. In offline RL, the corresponding target is further complicated by data coverage and bootstrapped value learning. For transitions excluded from retraining, $M_{\mathrm{ref}}$ may: (1) overestimate their values because of extrapolation error, (2) underestimate them because of conservative value estimation, or (3) still estimate them accurately through generalization. Relative to $M_{\mathrm{ori}}$, the desired value change may be positive, negative, or negligible. Random and negative rewards impose biased learning targets, and transition modification changes the continuation value. None provides consistent approximation of evaluations that would result from training only on $D_r$. %Similarly, maximizing the deviation of $Q_\mathrm{un}(\bm{s}, \bm{a})$ or $\pi_{\mathrm{un}}(\bm{s})$ from their original model counterparts for every $(\bm{s}, \bm{a})$ pairs in $D_f$ is also inappropriate, as the counterfactual value is absent. 

This limitation becomes stricter when $D_f$ is unavailable. Applying the same operations to $D_r$ would alter the rewards or transitions that should remain intact during retraining.  Finetuning bypasses this problem by making no modification to the retained data. Nevertheless, it starts from $M_{\mathrm{ori}}$, which has already learned from $D_f$ and $D_r$. Under a limited unlearning budget, retain-set optimization alone provides limited forces for weakening the influence inherited from this initialization.

These observations suggest a different route for forget-set-free offline RU. On the one hand, consider the difficulty of identifying the actual behaviors of $M_\mathrm{ref}$ on transitions from $D_f$ or $D_r$, one should avoid aggressive input-manipulations that prescribe instance-level changes. On the other hand, passive finetuning may fail to mitigate $D_f$ knowledge in limited time. Therefore, to provide close approximation for $M_\mathrm{ref}$, an unlearning method needs to weaken models' knowledge inherited from full-data training, while ensuring its behaviors is validly supported by the retain-set. In light of this, we present Reward-Conditional Correlation-Reduction Unlearning (RCCRU). Instead of prescribing how individual predictions should change, RCCRU operates on their batch-level correlation with the original model, using correlation reduction to weaken inherited prediction patterns without specifying counterfactual targets.

\subsection{Method Details}

An illustration of the forget-set-free offline RU pipeline and the RCCRU method is provided in Figure \ref{fig: RCCRU-framework}. Given a retained batch $B_r$, based on principles discussed in section \ref{sec:motivation}, RCCRU first uses the predictions of $M_\mathrm{ori}$ on $B_r$ as a batch-level reference, and optimizes $M_\mathrm{un}$ to reduce its prediction correlation with these references. Under this reduction, both the critic and actor are actively updated to alter their batch-level prediction associations with $M_\mathrm{ori}$.  After the reduction, RCCRU applies the learning objectives from $\mathcal{L}$ to finetune $M_\mathrm{un}$ on $D_r$ to selectively reinforce knowledge supported by $D_r$. Details of critic and actor update strategies are described as follows.

\paragraph{Critic Update.}

The critic estimates the long-term return of state-action pairs and provides the learning signal for actor optimization. Therefore, changes in critic predictions can further affect policy behavior. Inspired by the perturb-then-repair strategy in \cite{khalil25}, RCCRU updates $Q_\mathrm{un}$ in two stages: it first perturbs prediction patterns inherited from the original model, and then restores value estimation using the original offline RL objective on $D_r$.

In the first stage of updating $Q_\mathrm{un}$, for a retained transition $(\bm{s},\bm{a},r,\bm{s}^\prime)$, we construct the Bellman target of the original model as: $y_{\mathrm{ori}}=r+\gamma V_{\mathrm{ori}}(\bm{s}^\prime)$. It combines the observed reward with the continuation value predicted by $M_\mathrm{ori}$, thereby providing a target for value fitting on retained transitions that used by $M_{\mathrm{ori}}$ and is influenced by both $D_f$ and $D_r$.

RCCRU then reduces the correlation between the current critic prediction $Q_\mathrm{un}(\bm{s}, \bm{a})$ and the original model's target. However, directly suppressing the correlation between $Q_{\mathrm{un}}(\bm{s},\bm{a})$ and $y_{\mathrm{ori}}$ would also penalize their common dependence on $r$, although the immediate reward remains a valid learning signal in $D_r$. We therefore control for $r$ and suppress only their residual correlation. For a batch
$B_r=\{(\bm{s}_i,\bm{a}_i,r_i,\bm{s}^\prime_i)\}_{i=1}^{m}$, let $
q_{\mathrm{un},i}=Q_\mathrm{un}(\bm{s}_i,\bm{a}_i)$,
$y_{\mathrm{ori},i}=r_i+\gamma V_\mathrm{ori}(\bm{s}'_i)$.  Let $\bm{q}_\mathrm{un}$ and $\bm{y}_\mathrm{ori}$ denotes the corresponding vectors on $B_r$. The reward-conditional correlation is implemented as the following partial correlation:
\begin{equation}
	\mathrm{corr}_{q,y\mid r}(B_r)	=
	\frac{
		\mathrm{corr}_{q,y}(B_r)
		-
		\mathrm{corr}_{q,r}(B_r)
		\mathrm{corr}_{y,r}(B_r)
	}{
		\sqrt{
			\left(1-\mathrm{corr}_{q,r}^{2}(B_r)\right)
			\left(1-\mathrm{corr}_{y,r}^{2}(B_r)\right)
		}
	},
\label{eq:partial corr}
\end{equation}
where $\mathrm{corr}_{u,v}(B_r)$ denotes the Pearson correlation between $\{u_i\}_{i=1}^{m}$ and $\{v_i\}_{i=1}^{m}$ over the batch. Thus, $\mathrm{corr}_{q,y\mid r}(B_r)$ measures the correlation between $\bm{q}_\mathrm{un}$ and $\bm{y}_\mathrm{ori}$ after removing the correlation attributable to $r$. We use partial correlation as implementation rather than a nonlinear dependence criterion because RCCRU requires an efficient batch-level measure for weakening inherited prediction associations, rather than enforcing statistical independence.

The reduction is implemented in an adaptive manner. Denote $\operatorname{var}(\cdot)$ as variance of the input vector, we introduce:
\begin{equation}
	\rho_\mathrm{cri}(B_r) = \max (1, \frac{\operatorname{var}(\bm{q}_\mathrm{un}-\bm{y}_\mathrm{ori})}{\operatorname{var}(\bm{q}_\mathrm{ori}-\bm{y}_\mathrm{ori})}) \text{,}
	\label{eq:var ratio critic}
\end{equation}
as the variation extent on a batch when switching the critic from $Q_{\mathrm{ori}}$ to $Q_{\mathrm{un}}$. Based on it, we propose the correlation reduction objective for critic:
\begin{equation}
	L_\mathrm{corr}(B_r) = \frac{|\mathrm{corr}_{q,y\mid r}(B_r)|^{\omega_\mathrm{cri}}}{\omega_\mathrm{cri}}, 
	\label{eq:l critic corr}
\end{equation}
\begin{equation}
	\omega_\mathrm{cri} = 1+\log_2\rho_\mathrm{cri}(B_r).
\end{equation}
The stop gradient operation is applied to $\omega$. Since the measured $\mathrm{corr}_{q,y\mid r}(B_r)$ falls into $[-1, 1]$, the derivative of $|c|^\omega/\omega$ with respect to $|c|$ is
$|c|^{\omega-1}$, increasing $\omega_{\mathrm{cri}}$ attenuates the reduction gradient. This adaptive weighting further moderates perturbation as the critic increasingly deviates from the original model.

Adaptive correlation reduction controls the update strength but does not constrain the marginal scale of the  resulting value predictions. In particular, collapse toward low-variance predictions can make the correlation decrease and provide inadequate learning signals for subsequent optimization. We therefore constrain the batch mean and standard deviation of the critic outputs on retained data:
\begin{equation}
	L_\mathrm{moment}(B_r) = ||\mu(q_{un}) - \mu(q_{ori})|| +||\sigma(q_{un})-\sigma(q_{ori})||,
\end{equation}
where $\mu(\cdot)$ and $\sigma(\cdot)$ compute the batch mean and standard deviation, respectively. These constraints preserve only the batch-level location and scale of critic outputs, without requiring individual predictions to match $Q_\mathrm{ori}$. We then derive the critic objective in the suppression phase:
\begin{equation}
	L_\mathrm{cri-corr}(B_r) = L_\mathrm{corr}(B_r)+L_\mathrm{moment}(B_r) .
\end{equation} 
This phase changes the critic's inherited prediction associations while keeping its outputs within the original batch-level value scale. In the second phase, RCCRU instead applies $L_\mathrm{cri-ori}$, the objective from base algorithm $\mathcal{L}$ for critic. The perturbed critic is thereby optimized using the same retained-data evidence and learning objective available to retraining, directing value estimation toward patterns supported by $D_r$.

\paragraph{Actor Update.}

Although perturbing $Q_\mathrm{un}$ changes the learning signal for policy optimization, it does not directly modify action preferences inherited by $\pi_{\mathrm{un}}$ from $\pi_{\mathrm{ori}}$. Such preferences may persist during unlearning and continue to affect the coupled actor-critic optimization. In particular, for algorithms that bootstrap through current-policy actions, $\pi_{\mathrm{un}}$ also participates in constructing critic targets. We therefore directly reduce the correlation between predictions of $\pi_{\mathrm{un}}$ and $\pi_{\mathrm{ori}}$ on $B_r$.

Similar to Eq.(\ref{eq:var ratio critic}), we adapt the correlation strength according to the relative dispersion of the current and original actors' deviations from the recorded actions:
\begin{equation}
	\rho_\mathrm{act}(B_r) = \max (1, \frac{\operatorname{var}(\hat{\bm{a}}_\mathrm{un}-\bm{a})}{\operatorname{var}(\hat{\bm{a}}_\mathrm{ori}-\bm{a})}) \text{,}
\end{equation}
where $\bm{a}$ represent the recorded actions in $B_r$, $\hat{\bm{a}}_\mathrm{un}$ and $\hat{\bm{a}}_\mathrm{ori}$ denote the actions predicted by $\pi_{\mathrm{un}}$ and $\pi_{\mathrm{ori}}$, respectively, with the states in $B_r$. Let $\mathrm{corr}_{a_\mathrm{u}, a_\mathrm{o}\mid r}(B_r)$ denote the partial correlation between $\hat{\bm{a}}_\mathrm{un}$ and $\hat{\bm{a}}_\mathrm{ori}$ on $B_r$ given reward $r$ as conditions, which is computed similarly in Eq.(\ref{eq:partial corr}) of critic update. For multi-dimensional actions, we vectorize the batch action outputs before computing variance and partial correlation. We then propose:
\begin{equation}
	L_\mathrm{act-corr}(B_r) =  \frac{|\mathrm{corr}_{a_\mathrm{u}, a_\mathrm{o}\mid r}(B_r)|^{\omega_\mathrm{act}}}{\omega_\mathrm{act}},
\end{equation}
\begin{equation}
	 \omega_\mathrm{act} = 1+\log_2\rho_\mathrm{act}(B_r).
	\label{eq:l action corr}
\end{equation}
The stop gradient operation is also applied to $\omega_\mathrm{act}$. At each actor update interval, RCCRU performs two consecutive gradient steps. It first updates $\pi_{\mathrm{un}}$ using
$L_{\mathrm{act\text{-}corr}}$, followed by the original actor update function $L_{\mathrm{act\text{-}ori}}$ from $\mathcal{L}$ on $B_r$. Applying correlation reduction throughout actor optimization will continually weaken action associations inherited from $\pi_{\mathrm{ori}}$, while the base objective determines subsequent policy optimization from retained data.

\paragraph{Summary.} The workflow of RCCRU is organized as follows. (1) We divide the critic update process into two phases based on the unlearning budget. (2) At each unlearning iteration, RCCRU samples a batch $B_r\sim D_r$ and updates $Q_\mathrm{un}$ using $L_\mathrm{cri-corr}(B_r)$ in the first phase or $L_\mathrm{cri-ori}(B_r)$ in the second phase. (3) At each actor update interval, after the critic update, RCCRU computes $L_\mathrm{act-corr}(B_r)$ to update $\pi_{\mathrm{un}}$, then applies another update on $\pi_{\mathrm{un}}$ based on $L_\mathrm{act-ori}$.

\section{Experiment}

\subsection{Experimental Setup}

\begin{figure*}[htbp!]
	\centering
	\includegraphics[width=1.0\textwidth]{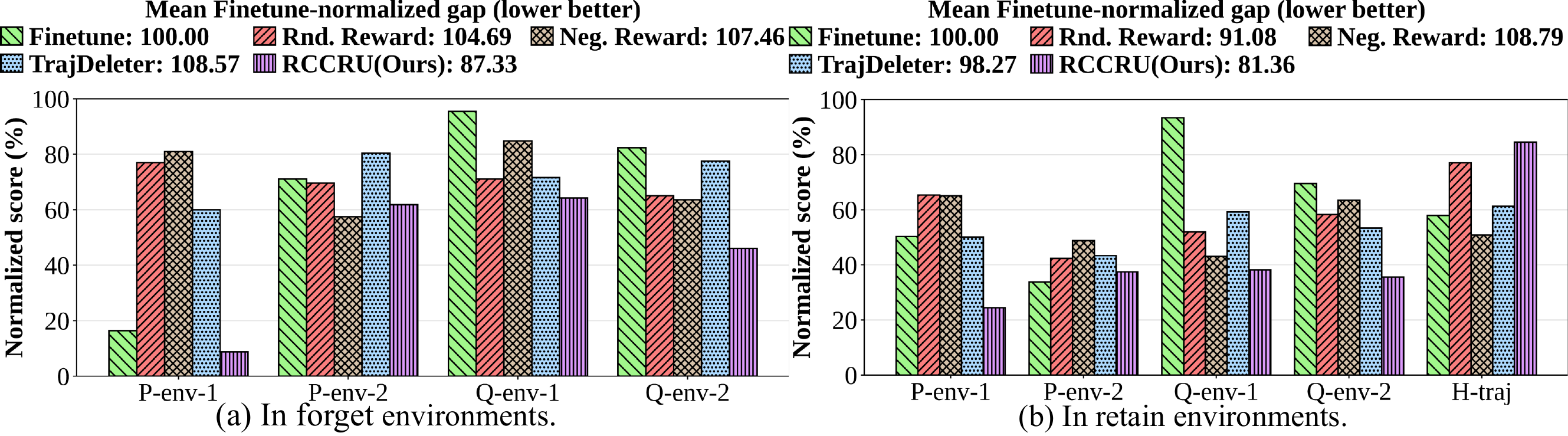}%
	\centering
	\caption{Rollout scores using $\min$-$\max$ normalization, and average rollout gap with retrained model, normalized by Finetune.}
	\label{fig: rollout gap forget env}
\end{figure*}

\paragraph{Benchmarks.} We use three different offline RL continuous control tasks in experiments, and design evaluation benchmarks based on the Minari interfaces \cite{Younis2024}. We study two types of offline RU: environment-level and trajectory-level unlearning. We design two environment-level unlearning tasks upon the Pointmaze datasets, denote them  as \textbf{P-env-\textcircled{1}} and \textbf{P-env-\textcircled{2}}. We also develop a new unlearning benchmark Quad-X that is built upon the PyFlyt simulator \cite{Tai2023}, with two settings \textbf{Q-env-\textcircled{1}} and \textbf{Q-env-\textcircled{2}}. Finally, we modify the Half-Cheetah evaluation protocol from \cite{Gong2025}, and introduce a trajectory-level unlearning setting \textbf{H-traj}. The model needs to unlearn trajectories that are randomly sampled. A detailed description of task configurations is provided in Appendix~\ref{app:tasks}.

\paragraph{Base Offline RL Algorithms.} We consider five different offline RL algorithms in implementing $\mathcal{L}$: Batch-Constrained deep $Q$-learning (BCQ) \cite{Fujimoto2019}, Bootstrapping Error Accumulation Reduction (BEAR) \cite{Kumar2019},  Implicit $Q$-Learning \cite{kostrikov2022offline}, Policy in the Latent Action Space with Perturbation (PLAS-P) \cite{Zhou2021}, and TD3PlusBC \cite{Fujimoto2021}. For Pointmaze tasks, BCQ, BEAR, IQL, PLAS-P and TD3PlusBC are implemented. For Quad-X tasks, BCQ,  IQL, TD3PlusBC are used. For Half-Cheetah task, BCQ, BEAR, IQL and PLAS-P are implemented.

\paragraph{Baselines.} To our knowledge, there is no published study focus on the forget-set-free offline RU setting. Existed forget-set-free MU studies are developed for supervised learning tasks, and can not be trivially adapted to our tasks. Therefore, following prior study \cite{Gong2025}, we introduce three approaches that have access to $D_f$ as baselines: Rnd. Rew., Neg. Rew., and TrajDeleter. It is worth noticing that methods above also apply finetuning on $D_r$ during $D_f$ updates. The finetuning on $D_r$ approach is also considered as a forget-set-free baseline, and we report the scaled results using finetuning as reference. 

\paragraph{Implementations.} For each task, we first train $M_\mathrm{ori}$ on $D$ using selected offline RL algorithms. Pointmaze and Half-Cheetah tasks take 2M steps of optimization, Quad-X task take 1M steps of optimization. The retrained reference model is built under same budgets. We then deploy unlearning methods with budgets set to 10k, 10k and 5k steps on Pointmaze, Half-Cheetah and Quad-X. For critic update, RCCRU assigns 30\% of unlearning steps to its first stage, and the rest for the second stage. For every task and involved algorithm, we use five seeds. A seed is used in data splitting, training, unlearning, and evaluations. 

\paragraph{Metrics.} We consider evaluating the unlearned model from its output actions, with different focus on alignment, utility and privacy. We use \textit{policy distance} (implemented by computing the Wasserstein distance between policy-induced value distributions) to examine the alignment between $M_\mathrm{un}$ and $M_\mathrm{ref}$ on $D_f$. \textit{Rollout gaps}, the absolute difference between $M_\mathrm{ref}$ and $M_\mathrm{un}$'s cumulative returns on selected environments (forget or retain), are used to test models' utility. As different tasks and algorithms have different scales, we report the geometry mean of unlearning methods' performance using the Fine-Tuning baseline for normalization. We also implement the \textit{ORLAuditor} from \cite{Du2024} as the auditing mechanism to investigate whether an unlearned model reveals its usage of the forget-set in its predictions. We report the auditing success rate of each method, and their gaps with $M_\mathrm{ref}$ averaged over each setting. Due to space constraints, a detailed description of metric and results (with confidence intervals, standard deviations and un-normalized per-algorithm performance) is given in Appendices~\ref{app:metrics} and~\ref{app:results}.

\subsection{Results and Discussion}

\begin{table}[htbp]
	\centering
	\small{
		\setlength{\tabcolsep}{1mm}
		\begin{tabular}{@{}lccccc@{}}
			\toprule
			\multirow{2}{*}{Setting} &\multirow{2}{*}{$M_\mathrm{ori}$} & \multicolumn{3}{c}{With $D_f$ Access} & \multirow{2}{*}{\makecell[c]{RCCRU \\ (Ours)}} \\
			\cmidrule(lr){3-5}
			& & Rnd.Rew. & Neg.Rew. & TrajDeleter & \\
			\midrule
			P-env-\textcircled{1} & 1.43 & 1.29 & 1.25 & 1.15 & \textbf{0.92} \\
			P-env-\textcircled{2} & 1.07  & \textbf{0.89} & \underline{0.90} & 0.92 & 0.97 \\
			\midrule
			Q-env-\textcircled{1}  & 1.03 & 1.01 & 1.17 & 1.05  & \textbf{0.60} \\
			Q-env-\textcircled{2} & 1.03 & 1.03 & 1.06 & 1.02  &\textbf{0.65} \\
			\midrule
			H-traj  & 1.03 & \underline{1.02} & 1.17 & 1.14 & 1.11 \\
			\midrule
			Average & 1.12 &   1.05 & 1.11 & 1.06  & \textbf{0.85} \\
			\bottomrule
		\end{tabular}
	}
	\caption{Finetune-normalized policy distance on $D_f$ across benchmarks. Best results are in bold, second-best results are underlined.}
	\label{tab:finetune-normalized-policy-distance}
\end{table}

\paragraph{Correlation Reduction improves upon the strong baseline finetuning, in policy alignment and reduces auditing gaps.}
We report policy distances in Table \ref{tab:finetune-normalized-policy-distance} and auditing results in Table \ref{tab:privacy-auditing results}. Finetuning provides a strong forget-set-free baseline despite no explicit operation on $D_f$, consistent with the missing-target analysis in Section \ref{sec:motivation}: manipulating forget transitions may impose surrogate targets inconsistent with retraining, whereas Finetuning preserves the original objective on $D_r$. Nevertheless, its policy alignment remains limited, particularly for environment-level unlearning. For H-traj, randomly removed trajectories largely overlap with the retained-data distribution, resulting in a smaller retraining-induced policy shift. Hence, additional perturbations from RCCRU or TrajDeleter provide limited alignment benefit over Finetuning. Despite this limited alignment benefit, RCCRU still achieves the lowest auditing gap among unlearning methods on H-traj. Overall, RCCRU improves upon the forget-set-free baseline in both evaluations, reducing the ORLAuditor gap in all five settings by 16.9\% on average and achieving smaller policy distances in all four environment-level settings. It also outperforms $D_f$-accessible baselines in three of five settings for policy distance and four of five settings for auditing gap. These results indicate that correlation reduction weakens influence inherited from full-data training beyond retained-data optimization, while preserving knowledge supported by $D_r$.

\begin{table}[htbp]
	\centering
	\small
	\setlength{\tabcolsep}{1mm}
	\begin{tabular}{@{}cccccc@{}}
		\toprule
		Method
		& P-env-\textcircled{1} & P-env-\textcircled{2}
		& Q-env-\textcircled{1} & Q-env-\textcircled{2}
		& H-traj \\
		\midrule
		
		Retrain
		& 3.70 & 4.03 & 13.09 & 38.54 & 17.53 \\
		\midrule
		
		\multirow{2}{*}{$M_\mathrm{ori}$}
		& 7.45 & 22.14 & 17.20 & 42.98 & 17.01 \\
		& (g:4.04) & (g:18.13) & (g:5.13)
		& (g:4.71) & (g:4.54) \\
		\midrule
		
		\multirow{2}{*}{Fine-Tuning}
		& 7.84 & 15.87 & 15.78 & 42.90 & 18.23 \\
		& (g:4.21) & \underline{(g:11.85)} & (g:3.44)
		& (g:4.62) & \underline{(g:3.18)} \\
		\midrule
		
		\multirow{2}{*}{Rnd.Rew.}
		& 6.96 & 20.26 & 15.17 & 42.31 & 16.48 \\
		& \textbf{(g:3.49)} & (g:16.26) & (g:3.78)
		& (g:5.10) & (g:3.23) \\
		\midrule
		
		\multirow{2}{*}{Neg.Rew.}
		& 7.23 & 19.71 & 15.77 & 43.32 & 14.80 \\
		& \underline{(g:3.61)} & (g:15.71) & \underline{(g:3.36)}
		& (g:4.89) & (g:6.03) \\
		\midrule
		
		\multirow{2}{*}{TrajDeleter}
		& 7.61 & 18.24 & 15.34 & 42.73 & 15.80 \\
		& (g:4.17) & (g:14.22) & (g:3.71)
		& \underline{(g:4.43)} & (g:3.85) \\
		\midrule
		
		\multirow{2}{*}{\makecell{RCCRU\\(Ours)}}
		& 7.67 & 13.87 & 14.94 & 40.81 & 17.74 \\
		& (g:4.02) & \textbf{(g:9.84)} & \textbf{(g:3.08)}
		& \textbf{(g:3.51)} & \textbf{(g:2.26)} \\
		\bottomrule
	\end{tabular}
	\caption{The success rates and gaps (\%) with reference in ORLAuditor evaluations, averaged over multiple seeds and base algorithms. The gaps ``(g: )'' are computed based on difference between the success rates of $M_\mathrm{un}$ and $M_\mathrm{ref}$ under same settings, and we report the mean values.}
	\label{tab:privacy-auditing results}
\end{table}

\paragraph{RCCRU reduces rollout gaps and reaches target approximation efficiently.}

Figure~\ref{fig: rollout gap forget env} shows that RCCRU achieves the smallest average rollout gaps in both forget and retain environments. These results indicate closer behavioral alignment with the retrained model while preserving retained-task utility.
\begin{table}[htbp]
	\centering
	\small{
		\setlength{\tabcolsep}{1mm}
		\begin{tabular}{cccc}
			\toprule
			Method 
			& Fail Rate 
			& Steps 
			& Wall Time (Min) \\
			\midrule
			
			Retrain 
			& 0.33 & 36k & 7.92  \\
			\midrule
			
			Fine-Tuning
			& 0 & 3k & 0.62 \\
			\midrule
			
			Rnd.Rew.
			& 0.61 & 9.5k & 1.56 \\
			\midrule
			
			Neg.Rew.
			& 0.56 & 20k & 2.51 \\
			\midrule
			
			RCCRU(Ours)
			& 0 & 2.5k & 0.61\\
			\bottomrule
		\end{tabular}
	}
	\caption{The fail rate of methods in matching TrajDeleter's performance in 10k steps, and the median values of steps and wall time they costed to achieve approximation.}
	\label{tab:cost-efficiency}
\end{table}

We further evaluate the cost efficiency of the RU methods on P-env-\textcircled{1} and P-env-\textcircled{2}, using three seeds and three base algorithms (IQL, PLAS-P, and TD3+BC). For each setting, the policy distance achieved by TrajDeleter after 10k steps is used as the target threshold. Each method, including Retrain, is optimized for at most 100k steps and evaluated every 500 steps. A run is considered successful once its policy distance remains below the threshold for two consecutive evaluations. As shown in Table \ref{tab:cost-efficiency}, RCCRU and Finetuning require the fewest optimization steps and wall-clock time to reach the target, whereas Rnd. Rew. and Neg. Rew. fail to do so in several settings. RCCRU incurs a higher per-step cost than Finetuning because of the additional partial correlation computation, although predictions of $M_{\mathrm{ori}}$ on $D_r$ can be pre-computed and cached.

\subsection{Ablation Studies}

We examine the major designs of RCCRU on three tasks, with results averaged over five seeds in Table \ref{tab:ablation studies}. The critic- and actor-side designs exhibit complementary effects. Critic-side correlation reduction primarily affects rollout-level approximation, with the two-phase update strategy and moment constraints regulating the resulting critic perturbation. In contrast, actor-side correlation reduction has a more direct impact on auditing and policy alignment, while the interleaved actor update further improves rollout performance.

\begin{table}[htbp]
	\centering
	\small{
		\setlength{\tabcolsep}{1mm}
    \begin{tabular}{lccccc}
	\toprule
	Task-Metric  & \makecell{w/o\\ $L_\mathrm{act-corr}$} & \makecell{w/o\\ act. int.}  & \makecell{w/o\\ $L_\mathrm{cri-corr}$}   & \makecell{w/o\\ phases}  & \makecell{w/o\\ $L_\mathrm{moment}$}  \\
	\midrule
	P-env-\textcircled{1}-A  & 1.22 & 1.08 & \underline{0.96} & 1.02 & \textbf{0.92} \\
	 P-env-\textcircled{2}-A  & 1.34 & 1.03 & 1.01 & 1.00 & \textbf{0.98} \\
	Q-env-\textcircled{1}-A  & 1.00 & \textbf{0.95} & 1.02 & \underline{0.96} & 0.98 \\
		\midrule
	P-env-\textcircled{1}-D  & 1.09 & 1.02 & 1.00 & \underline{0.99} & \textbf{0.92} \\
	P-env-\textcircled{2}-D  & 1.01 & \underline{0.98} & 0.99 & 0.98 & \textbf{0.98} \\

	Q-env-\textcircled{1}-D  & 1.44 & \textbf{0.97} & 1.01 & 1.05 & 1.02 \\
		\midrule
	P-env-\textcircled{1}-R  & 1.45 & 1.46 & \underline{1.23} & 1.64 & 1.40 \\
	P-env-\textcircled{2}-R  & \underline{1.05} & 1.14 & 1.05 & 1.15 & 1.20 \\
	Q-env-\textcircled{1}-R  & 1.01 & \textbf{0.97} & 0.99 & \underline{0.98} & 1.04 \\

	\bottomrule
\end{tabular}
	}
	\caption{Performance of RCCRU when detaching certain designs. Results are normalized based on RCCRU performance. ``A'' in metric denotes the auditing gap. ``D'' denotes the policy alignment distance. ``R'' denotes the rollout gap.  ``w/o act. int.'' represents the approach that updates actors via $L_\mathrm{act-ori}+L_\mathrm{act-corr}$. ``w/o phases'' represents the approach that update critics via $L_\mathrm{cri-ori}+L_\mathrm{cri-corr}$.}
	\label{tab:ablation studies}
\end{table}

\section{Conclusion}

In this paper, we introduce the problem of forget-set-free offline reinforcement unlearning. We analyze the potential mismatch of existing input-manipulation-based RU approaches. We propose RCCRU, an unlearning method that operates based on the original model and retain-set. RCCRU reduces reward-conditional correlations between predictions of the unlearning and original models, with adaptive suppression and moment constraints to regulate the unlearning process. Coupled with finetuning, RCCRU indirectly mitigates the influence of forget-set, while preserving retain-set knowledge. Experiments across multiple benchmarks demonstrate the efficacy and efficiency of RCCRU, with clear improvement over the current forget-set-free baseline, and outperforms prior approaches that with forget-set access in multiple settings. These results suggest that regularizing inherited prediction patterns, combined with retained-data recovery, provides a promising direction for reinforcement unlearning.

\section*{Acknowledgments}
We would like to thank the anonymous reviewers for their constructive comments. The work of F. Ye and H. Zhang is supported by Jiangsu Frontier Technology R\&D Program BF2025007, the National Natural Science Foundation of China (Grant No. 62401258) and the Natural Science Foundation of Jiangsu Province (Grant No. BK20241380). This work is partially supported by High Performance Computing Platform of Nanjing University of Aeronautics and Astronautics.  
\bibliography{references}

\clearpage
\appendix
\section*{Appendix}
\section{Experiments}\label{app:experiments}

\subsection{Hardware and Implementation}

All experiments are conducted on a workstation equipped with one NVIDIA GeForce RTX 2080 Ti GPU and 48 GB of system memory. We use Python 3.8.18 on Ubuntu 20.04.

We organize the datasets using the Minari interface \cite{Younis2024} and extend its data-management scripts to support dataset partitioning according to different unlearning requests. Following \citet{Gong2025}, we implement the base offline RL algorithms using a modified version of d3rlpy \cite{Seno2022} that incorporates TrajDeleter. The implementation is included in the submitted code. 

Algorithm \ref{alg:rccru} summarizes the workflow of RCCRU. The critic-phase proportion $\alpha$ is set to 30\% in all experiments.  When computing the correlations in $L_\mathrm{cri-corr}(B_r)$ and $L_\mathrm{act-corr}(B_r)$, including $\mathrm{corr}_{q,y\mid r}(B_r)$, $\mathrm{corr}_{a_\mathrm{u}, a_\mathrm{o}\mid r}(B_r)$, and Pearson correlation covariates like $\mathrm{corr}_{q,y}(B_r)$, we add a small constant $\epsilon=1e-8$ to the denominators for numerical stability.

\begin{algorithm}[htbp]
	\caption{RCCRU for Forget-Set-Free Offline RU}
	\label{alg:rccru}
	\begin{algorithmic}[1]
		\REQUIRE Original model $M_\text{ori}$, unlearning model $M_\text{un}$ initialized with $M_\text{ori}$, retain-set $D_r$, critic phase proportion $\alpha$, unlearning epoch budget $N$.

		\STATE Freeze the parameters of $M_\text{ori}$.
		\STATE Pre-compute and cache $M_\text{ori}$'s outputs:
		$\bm{y}_\mathrm{ori}, \hat{\bm{a}}_\mathrm{ori}$ on $D_r$.

		\FOR{$n$ in $\operatorname{range}(N)$}
		\STATE Sample mini-batch $B_r \sim D_r$.

		\IF{$n \leq N \times \alpha$}
		\STATE Update $Q_\mathrm{un}$ via $L_\mathrm{cri-corr}(B_r)$.
		\ELSE
		\STATE Update $Q_\mathrm{un}$ via $L_\mathrm{cri-ori}(B_r)$.
		\ENDIF
		\STATE Update $\pi_\mathrm{un}$ via $L_\mathrm{act-corr}(B_r)$.
		\STATE Update $\pi_\mathrm{un}$ via $L_\mathrm{act-ori}(B_r)$.
		\ENDFOR

		\RETURN unlearned model $M_\text{un}$
	\end{algorithmic}
\end{algorithm}

We implement Negative Reward (Neg. Rew.) by negating the rewards of transitions in $D_f$, while retaining the original transitions in $D_r$. The model is then updated through interleaved optimization on $D_f$ and $D_r$, following the first, forget-oriented phase of TrajDeleter.

The Random Reward (Rnd. Rew.) approach is implemented by replacing rewards of transitions in $D_f$ with values sampled from $\operatorname{uniform}(r_\mathrm{min}, r_\mathrm{max})$, where $r_\mathrm{min}, r_\mathrm{max}$ are the minimum and maximum rewards among transitions in $D_f$. The model is subsequently updated on the union of the modified $D_f$ and the original $D_r$.

\subsection{Task Configurations}\label{app:tasks}

\begin{figure}[htbp!]
	\centering
	\includegraphics[width=\columnwidth]{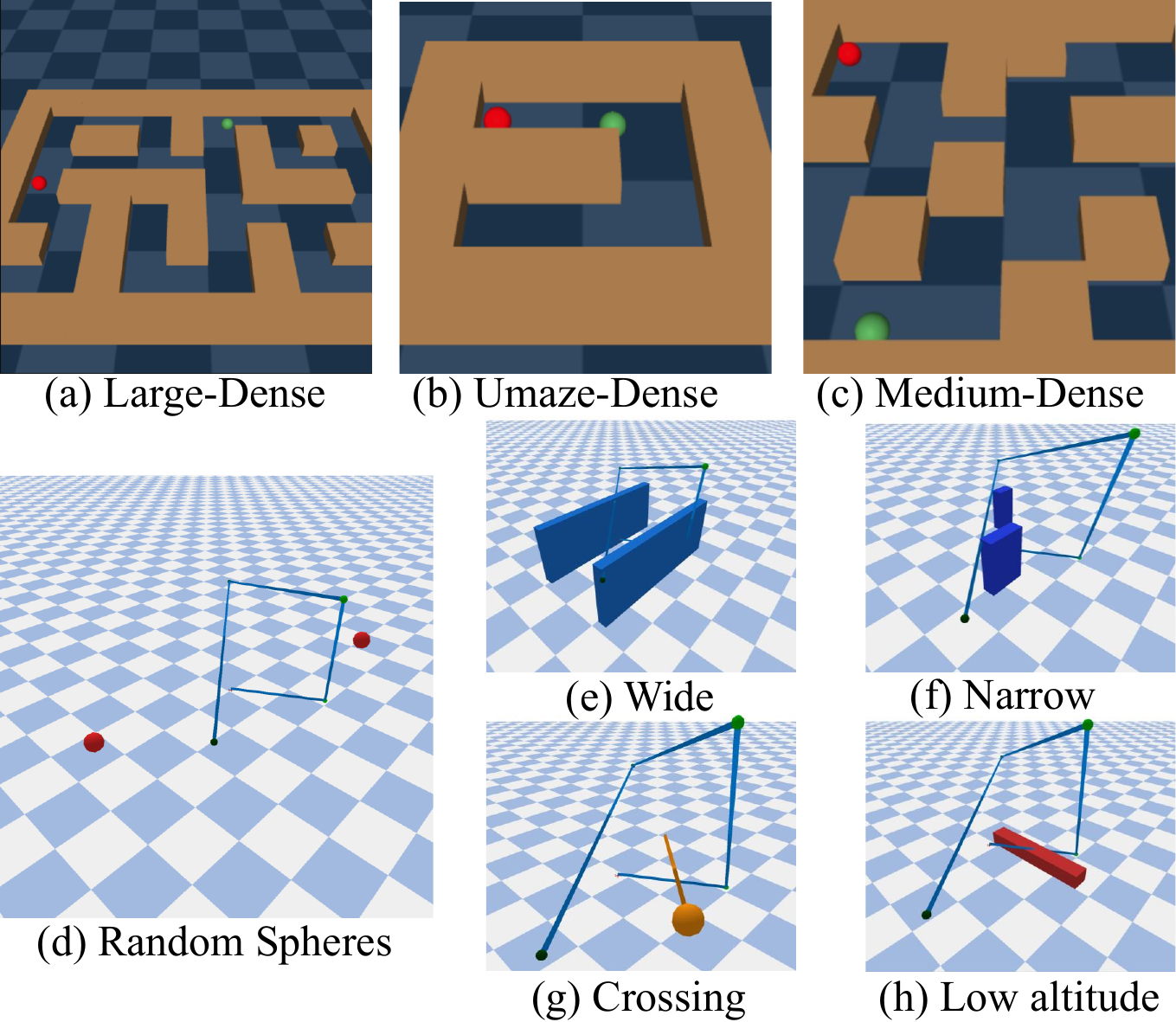}%
	\centering
	\caption{Illustrations of environments considered in environment-level unlearning tasks. (a)-(c) are used in Pointmaze tasks, (d)-(h) are used in Quad-X tasks.}
	\label{fig: exp overview}
\end{figure}

We construct the experimental tasks using three continuous-control simulators: Pointmaze from D4RL \cite{Fu2020}, Quad-X developed with PyFlyt \cite{Tai2023}, and Half-Cheetah from MuJoCo \cite{Todorov2012}. Figure \ref{fig: exp overview} illustrates the environments used in the environment-level unlearning tasks.

\paragraph{Pointmaze.} We use three datasets provided through Minari \cite{Younis2024}: \verb|large-dense-v2|, \verb|umaze-dense-v2| and \verb|medium-dense-v2|. Each dataset contains trajectories generated by a proportional–derivative controller that follows a sequence of waypoints until reaching the goal. The suffix \verb|dense| indicates that the environments use dense reward functions. The original offline RL model is trained jointly on all three datasets and is subsequently required to forget either \verb|large-dense-v2| or \verb|umaze-dense-v2|.

\paragraph{Quad-X.} We extend the base environments provided by PyFlyt \cite{Tai2023} and construct five variants with different layouts and obstacles: \verb|random-spheres-v0|, \verb|wide-v0|, \verb|narrow-v0|, \verb|crossing-v0| and \verb|low-altitude-v0|. We deploy the SAC algorithm to train an online RL agent \cite{Haarnoja2018a} for 5M steps on all environments and use the resulting policy to collect offline demonstrations in the five environments. The original offline RL model is trained jointly on all five datasets and is subsequently required to forget either \verb|crossing-v0| or \verb|low-altitude-v0|. Due to the file-size limit of OpenReview, the Quad-X datasets are not included in the current submission and will be released publicly.

\paragraph{Half-Cheetah.} We adapt the experimental protocol of \citet{Gong2025}. In their implementation, the forget trajectories are selected from a fixed terminal portion of the demonstrations. In our setting, the forget trajectories are instead sampled randomly. The original model is trained on the \verb|expert-v0| and \verb|medium-v0|, to trained the offline RL model. The model is then required to forget 10\% of the trajectories in \verb|expert-v0|. Both datasets are available through Minari \cite{Younis2024}.

Table \ref{tab:dataset structure} summarizes the dataset statistics, and Table \ref{tab:experiment settings} specifies the dataset partition used for each unlearning task..

\begin{table}[htbp]
	\centering

	\small
	\setlength{\tabcolsep}{1pt}

	\begin{tabular}{cccc}
		\toprule
		Benchmark & Dataset & Total Steps & Episodes \\
		\midrule

		& \texttt{large-dense-v2} & 1M & 3360 \\
		\cmidrule{2-4}
		Pointmaze	& \texttt{umaze-dense-v2} & 1M & 13210 \\
		\cmidrule{2-4}
		& \texttt{medium-dense-v2} & 1M & 4752 \\
		\midrule
		& \texttt{random-spheres-v0} & 200k & 674 \\
		\cmidrule{2-4}
		& \texttt{wide-v0} & 200k & 665 \\
		\cmidrule{2-4}
		Quad-X	& \texttt{narrow-v0} & 200k & 667 \\
		\cmidrule{2-4}
		& \texttt{crossing-v0} & 200k & 676 \\
		\cmidrule{2-4}
		& \texttt{low-altitude-v0} & 200k & 684 \\
		\midrule
		\multirow{2}{*}{Half-Cheetah}
		& \texttt{expert-v0} & 1M & 1000 \\
		\cmidrule{2-4}
		& \texttt{medium-v0} & 1M & 1000 \\
		\bottomrule
	\end{tabular}

	\caption{Dataset structure}
	\label{tab:dataset structure}
\end{table}

\begin{table}[htbp]
	\centering

	\small
	\setlength{\tabcolsep}{2pt}
	\renewcommand{\arraystretch}{1.15}

	\begin{tabularx}{\columnwidth}{@{}l l X@{}}
		\toprule
		Benchmark & Datasets & Settings and Specs. \\
		\midrule

		Pointmaze
		&
		\makecell[l]{
			(\texttt{large-dense-v2},\\
			\texttt{umaze-dense-v2},\\
			\texttt{medium-dense-v2})
		}
		&
		\makecell[l]{
			env-level-\textcircled{1}: \\ (0.0,1.0,1.0), 2M steps\\
			env-level-\textcircled{2}: \\ (1.0,0.0,1.0), 2M steps
		}
		\\

		\midrule

		Quad-X
		&
		\makecell[l]{
			(\texttt{random-spheres-v0},\\
			\texttt{wide-v0},\\
			\texttt{narrow-v0},\\
			\texttt{crossing-v0},\\
			\texttt{low-altitude-v0})
		}
		&
		\makecell[l]{
			env-level-\textcircled{1}: (1.0,1.0,\\1.0,0.0,1.0), 1M steps \\
			env-level-\textcircled{2}: (1.0,1.0,\\1.0,1.0,0.0), 1M steps
		}
		\\

		\midrule

		Half-Cheetah
		&
		\makecell[l]{
			(\texttt{expert-v0},\\
			\texttt{medium-v0})
		}
		&
		\makecell[l]{
			traj-level-\textcircled{1}: (0.9, 1.0),\\
			2M steps
		}
		\\
		\bottomrule
	\end{tabularx}
	\caption{Dataset usage of unlearning tasks.}
	\label{tab:experiment settings}
\end{table}

\subsection{Evaluation Metrics and Normalization}\label{app:metrics}

We evaluate the unlearned models using three metrics: policy alignment distance, ORLAuditor success rate gap, and rollout gap.

\paragraph{Policy Alignment Distance.} Since the considered offline RL algorithms involve both deterministic and stochastic policies, we adopt a unified value-based measure of policy distance. Given states sampled from $D_f$, we query $\pi_\mathrm{un}$ and $\pi_\mathrm{ref}$ to obtain their predicted actions, denoted by $\hat{\bm{a}}_{un}$ and $\hat{\bm{a}}_{ref}$, respectively. We then evaluate these actions using the fixed original critic $Q_\mathrm{ori}$, producing two policy-induced value distributions. Their Wasserstein distance is reported as the policy alignment distance. By evaluating different action choices through the same critic, this metric measures policy disagreement in terms of their estimated long-term returns rather than raw action-space differences.

\paragraph{ORLAuditor Success Rate Gap.} We adapt the ORLAuditor \cite{Du2024} to the unlearning settings. Given a suspect model $M_\mathrm{sus}$ and the suspect dataset $D_f$, ORLAuditor trains an auxiliary critic through temporal-difference updates and constructs shadow policies using the same offline RL algorithm as $M_\mathrm{sus}$. The auditing decision is based on the discrepancy between the values induced by $M_\mathrm{sus}$ and those induced by the shadow policies, followed by statistical testing. The original implementation considers four discrepancy measures: L1-norm, L2-norm, Cosine similarity and Wasserstein distance. We average the auditing success rates obtained using these four measures and report the absolute gap between the success rates of $M_\mathrm{un}$ and $M_\mathrm{ref}$. For each auditing job, the auxiliary critic and shadow policies are trained for 10k steps, and five shadow policies are constructed.

Although policy-alignment distance and ORLAuditor both use policy-induced value distributions, they evaluate different properties. Policy alignment directly compares the actions selected by $\pi_\mathrm{un}$ and $\pi_\mathrm{ref}$ through the fixed critic $Q_\mathrm{ori}$. In contrast, ORLAuditor examines whether a suspect policy exhibits evidence associated with training on $D_f$, relative to the shadow policies. Therefore, a model may achieve an auditing result close to $M_\mathrm{ref}$ without selecting closely aligned actions, and close policy alignment does not necessarily imply an identical auditing outcome.

\paragraph{Rollout Gap:} We evaluate deployment-level behavior using the absolute difference between the cumulative returns of $M_\mathrm{un}$ and $M_\mathrm{ref}$. For each model and evaluation environment, we perform 50 rollout episodes using matched evaluation seeds and use the mean cumulative return as the model’s rollout score. For environment-level unlearning tasks, results are reported separately on the forget environment and the retained environments. To visualize rollout scores in Figure~\ref{fig: rollout gap forget env} of the main text, we apply min–max normalization across the unlearning methods evaluated under the same experimental configuration. Let $S_i$ denote the rollout score of the model produced by the i-th unlearning method. Its normalized score is:
$$\tilde{S}_i = \frac{ S_{i}-\min_{1\leq j\leq n} S_j}{\max_{1\leq j\leq n} S_j-\min_{1\leq j\leq n} S_j},$$
where $n$ is the number of evaluated unlearning methods. This normalization is used only to present relative rollout scores within each matched configuration.

\paragraph{Gap Normalization and Aggregation.} The raw scales of policy-alignment and rollout gaps vary substantially across tasks and base offline RL algorithms. We therefore normalize each gap relative to the corresponding Finetuning result. Specifically, for every unlearning method, the measured gap is divided by the Finetuning gap obtained under the same unlearning request, base offline RL algorithm, evaluation environment, and random seed. Under this normalization, Finetuning has a value of 1, and values below 1 indicate smaller discrepancies from $M_\mathrm{ref}$.

For the cross-algorithm policy-alignment results and rollout-gap figures reported in the main text, we first average the normalized results over seeds for each base algorithm and then compute their geometric mean:
$$\mathrm{Gap} = \left(\prod^{n}_{i=1}\mathrm{Gap}_i\right)^{\frac{1}{n}},$$
where $n$ denotes numbers of offline RL algorithms involved, and $\mathrm{Gap}_i$ is the averaged gap measured on the $i$-th algorithm.

\subsection{Offline RL Algorithms and Configurations}

We briefly introduce the offline RL algorithms used as base learners and summarize their experimental configurations.

\paragraph{BCQ.} Batch-Constrained $Q$-learning (BCQ) \cite{Fujimoto2019} integrates a generative model to implement batch-constraint: minimizing the deviation between candidate actions with action records of the dataset. To advocate action diversity, it also utilizes a perturbation model to perturb each selected action. The objective of BCQ can be defined as:
$$
\pi(\bm{s}) = \operatorname{argmax}_{\bm{a}_i+\xi_\phi(\bm{s},\bm{a}_i,\Phi)}Q_\theta(\bm{s},\bm{a}_i+\phi(\bm{s},\bm{a}_i,\Phi)),
$$
$$
{\bm{a}_i\sim G_\omega(\bm{s})}^n_{i=1},
$$
where $G_\omega(\bm{s})$ is implemented as a conditional variational auto-encoder (VAE) to generate candidate actions, $\xi_\phi(\bm{s},\bm{a}_i,\Phi)$ is the perturbation model which outputs an adjustment to the action in range $[-\Phi,\Phi]$.  The perturbation model is updated by the deterministic policy gradient algorithm with signals from $Q_\theta$. 

\paragraph{BEAR.} Bootstrapping Error Accumulation Reduction (BEAR) \cite{Kumar2019} uses the maximum mean discrepancy (MMD) with a Gaussian kernel to constraint the actor. The objective of BEAR can be described as maximizing the expected cumulative returns of a policy while satisfying constraints:
$$
J(\phi) = \mathbb{E}_{\bm{s}\sim D, \bm{a}\sim \pi_\phi(\cdot|\bm{s})}[Q^\pi(\bm{s},\bm{a})]
$$
$$
\text{s.t.} \operatorname{MMD}(\pi_\phi(\cdot|\bm{s}), \hat{\pi}_{\beta}(\cdot|\bm{s}))\leq \epsilon,
$$
where $\operatorname{MMD}(\cdot,\cdot)$ denotes the MMD measurement, $\pi_{\beta}$ is the approximated behavior policy fitted through MSE loss with recorded actions in $D$.

\paragraph{IQL.} Implicit $Q$-Learning (IQL) \cite{kostrikov2022offline} explicitly avoids querying values of unseen actions (actions that not in the pre-collected dataset). It first train a state value function $V_\psi$ via expectile regression:
$$
L_V(\psi) = \mathbb{E}_{(\bm{s},\bm{a})\sim D}[L^\tau_2 Q_\theta(\bm{s},\bm{a})-V_\psi(\bm{s})],
$$
where $L^\tau_2(u)=|\tau-\bm{1}(u<0)|u^2$. The $Q$-function is trained with $V_\psi$ to avoid query unseen actions. The policy function is trained by using advantage weighted regression: 
$$
L_\pi(\phi) = \mathbb{E}_{(\bm{s}, \bm{a})\sim D}[\operatorname{exp}(\beta(Q_\theta)-V_\psi(\bm{s}))\log \pi_\phi(\bm{a}|\bm{s})],
$$
where $\beta$ is an inverse temperature.

\paragraph{PLAS-P.} Policy in the Latent Action Space with Perturbation (PLAS-P) \cite{Zhou2021} trains the policy in latent space of Conditional VAE. A perturbation layer is incorporated to produce OOD actions. The action (prior to perturbation) is predicted by decoding the latent action:
$$ 
\hat{\bm{a}}=p_\beta(\bm{a}|\bm{s},\bm{z} = \pi_\phi(\bm{s})),
$$
where $\beta$ represents the parameters of the decoder in conditional VAE.

\paragraph{TD3+BC.} Built upon the Twin Delayed Deep Deterministic Policy Gradient (TD3) \cite{Fujimoto2018}, TD3+BC \cite{Fujimoto2021} introduce a Behavior Cloning (BC) regularization term, as:
$$
J(\phi) = \mathbb{E}_{(\bm{s},\bm{a})\sim D}[\lambda Q(\bm{s},\pi(\bm{s}))-(\bm{a}-\pi(\bm{s}))^2],
$$
$$
\lambda = \frac{\alpha}{\frac{1}{N}\sum_{i=1}^{N}|Q(\bm{s}_i,\bm{a}_i)|}.
$$
Here $\lambda$ is a hyperparameter that balances value maximization and behavior cloning, and $\alpha$ is a hyper-parameter.

\paragraph{Configuration in Experiments.}
Tables~\ref{tab:algo config in pointmaze} and~\ref{tab:algo config in quadx} list the hidden layer widths and learning rates (LR). All networks use ReLU activations and the Adam optimizer. The actor uses the same hidden layer widths as the critic.

\begin{table}[!ht]
    \centering
    \footnotesize
    \setlength{\tabcolsep}{2pt}
    \begin{tabular*}{\columnwidth}{@{\extracolsep{\fill}}lccc@{}}
        \toprule
        Algorithm & Critic & Actor & Imitator \\
        \midrule
        BCQ & \makecell{[400,300]\\LR: 1e-3} & LR: 1e-3 & \makecell{[750,750]\\LR: 1e-3} \\
        \midrule
        BEAR & \makecell{[256,256]\\LR: 3e-4} & LR: 1e-4 & \makecell{[750,750]\\LR: 3e-4} \\
        \midrule
        IQL & \makecell{[256,256,256]\\LR: 3e-4} & LR: 1e-4 & -- \\
        \midrule
        PLAS-P & \makecell{[400,300]\\LR: 1e-3} & LR: 1e-4 & \makecell{[750,750]\\LR: 1e-4} \\
        \midrule
        TD3+BC & \makecell{[256,256,256]\\LR: 3e-4} & LR: 1e-4 & -- \\
        \bottomrule
    \end{tabular*}
    \caption{Network configurations for Pointmaze and Half-Cheetah. The observation and action dimensions are 8 and 2 for Pointmaze and 17 and 6 for Half-Cheetah.}
    \label{tab:algo config in pointmaze}
\end{table}

\begin{table}[!ht]
    \centering
    \footnotesize
    \setlength{\tabcolsep}{1pt}
    \begin{tabular*}{\columnwidth}{@{\extracolsep{\fill}}lccc@{}}
        \toprule
        Algorithm & Critic & Actor & Imitator \\
        \midrule
        BCQ & \makecell{[256,256,256,256]\\LR: 1e-5} & LR: 1e-5 & \makecell{[512,512,512,512]\\LR: 1e-5} \\
        \midrule
        IQL & \makecell{[256,256,256,256]\\LR: 3e-5} & LR: 1e-5 & -- \\
        \midrule
        TD3+BC & \makecell{[256,256,256,256]\\LR: 3e-4} & LR: 1e-4 & -- \\
        \bottomrule
    \end{tabular*}
    \caption{Network configurations for Quad-X. The observation and action dimensions are 77 and 4, respectively.}
    \label{tab:algo config in quadx}
\end{table}

\clearpage
% One table per base algorithm. Each panel includes all applicable tasks.
\newenvironment{resulttable}[2]{%
    \par\bigskip\noindent\begin{minipage}{\columnwidth}
    \centering
    \captionsetup{position=top,skip=3pt}
    \captionof{table}{#1}\label{#2}%
    \footnotesize
    \setlength{\tabcolsep}{1.6pt}
}{\end{minipage}\par}
\newcommand{\resultpanel}[2]{%
    \par\medskip{\bfseries #1\par}\smallskip
    \resizebox{\linewidth}{!}{%
        \begin{tabular}{@{}l*{5}{w{c}{40pt}}@{}}
            \toprule
            Setting & Rnd.Rew. & Neg.Rew. & TrajDeleter & Finetune & RCCRU \\
            \midrule
            #2
            \bottomrule
        \end{tabular}%
    }\par
}

\subsection{Detailed Evaluation Results and Discussions}\label{app:results}

Tables~\ref{tab:results-bcq}--\ref{tab:results-plasp} group results by base algorithm. Each mean across seeds appears above its bootstrapped 95\% confidence interval (CI) or, for rollout gaps, its standard deviation. The suffixes -f and -r denote forget and retain environments. Bold and underlined means mark the best and second-best results, respectively. Section~\ref{sec: statistical tests} reports paired tests.

\begin{resulttable}{BCQ results on all five tasks.}{tab:results-bcq}
    \renewcommand{\arraystretch}{1.04}
    \resultpanel{Policy alignment distance (95\% CI)}{
            \multirow{2}{*}{P-env-\textcircled{1}} & 4.68 & 4.07 & 3.95 & \underline{3.69} & \textbf{3.48} \\
                & {\scriptsize [3.92, 5.36]} & {\scriptsize [3.28, 4.86]} & {\scriptsize [3.38, 4.46]} & {\scriptsize [3.12, 4.21]} & {\scriptsize [2.92, 4.00]} \\
            \multirow{2}{*}{P-env-\textcircled{2}} & \underline{2.41} & \textbf{2.39} & 3.35 & 3.98 & 3.89 \\
                & {\scriptsize [1.80, 3.10]} & {\scriptsize [1.83, 3.07]} & {\scriptsize [2.45, 4.27]} & {\scriptsize [2.85, 5.11]} & {\scriptsize [2.80, 4.97]} \\
            \midrule
            \multirow{2}{*}{Q-env-\textcircled{1}} & \textbf{11.38} & 13.79 & 13.67 & 13.66 & \underline{13.66} \\
                & {\scriptsize [6.36, 16.40]} & {\scriptsize [7.72, 19.69]} & {\scriptsize [8.41, 18.93]} & {\scriptsize [7.61, 18.95]} & {\scriptsize [7.56, 19.12]} \\
            \multirow{2}{*}{Q-env-\textcircled{2}} & \textbf{10.11} & 10.85 & \underline{10.78} & 11.43 & 11.34 \\
                & {\scriptsize [6.58, 12.58]} & {\scriptsize [7.54, 13.55]} & {\scriptsize [7.75, 13.50]} & {\scriptsize [8.17, 14.51]} & {\scriptsize [8.10, 14.32]} \\
            \midrule
            \multirow{2}{*}{H-traj} & 52.56 & 68.99 & 50.08 & \textbf{45.82} & \underline{47.89} \\
                & {\scriptsize [37.23, 70.52]} & {\scriptsize [49.46, 88.53]} & {\scriptsize [25.98, 78.72]} & {\scriptsize [34.95, 57.78]} & {\scriptsize [39.34, 57.75]} \\
    }
    \resultpanel{ORLAuditor success rate gap (95\% CI)}{
            \multirow{2}{*}{P-env-\textcircled{1}} & \textbf{9.96} & \underline{10.71} & 13.10 & 13.04 & 13.26 \\
                & {\scriptsize [8.83, 10.76]} & {\scriptsize [9.19, 11.76]} & {\scriptsize [11.57, 14.59]} & {\scriptsize [11.51, 14.60]} & {\scriptsize [11.33, 14.83]} \\
            \multirow{2}{*}{P-env-\textcircled{2}} & 44.17 & 40.61 & 38.72 & \textbf{30.08} & \underline{31.44} \\
                & {\scriptsize [42.23, 46.10]} & {\scriptsize [38.49, 42.60]} & {\scriptsize [35.53, 41.91]} & {\scriptsize [28.42, 31.66]} & {\scriptsize [27.46, 35.42]} \\
            \midrule
            \multirow{2}{*}{Q-env-\textcircled{1}} & 3.46 & 3.32 & 2.78 & \underline{2.50} & \textbf{2.35} \\
                & {\scriptsize [1.28, 5.18]} & {\scriptsize [1.00, 5.64]} & {\scriptsize [1.30, 4.31]} & {\scriptsize [1.04, 3.96]} & {\scriptsize [1.07, 3.62]} \\
            \multirow{2}{*}{Q-env-\textcircled{2}} & 7.08 & 5.62 & 5.83 & \underline{5.34} & \textbf{5.26} \\
                & {\scriptsize [5.40, 8.91]} & {\scriptsize [4.20, 7.04]} & {\scriptsize [4.31, 7.34]} & {\scriptsize [4.28, 6.50]} & {\scriptsize [4.07, 6.56]} \\
            \midrule
            \multirow{2}{*}{H-traj} & 8.85 & 11.20 & 9.30 & \textbf{5.80} & \underline{5.85} \\
                & {\scriptsize [3.50, 14.20]} & {\scriptsize [4.65, 17.75]} & {\scriptsize [3.40, 16.50]} & {\scriptsize [3.15, 10.35]} & {\scriptsize [2.20, 10.65]} \\
    }
    \resultpanel{Rollout gap (mean and standard deviation)}{
            \multirow{2}{*}{P-env-\textcircled{1}-f} & 94.25 & 90.53 & 88.64 & \underline{45.18} & \textbf{20.88} \\
                & {\scriptsize $(\pm\,50.41)$} & {\scriptsize $(\pm\,36.04)$} & {\scriptsize $(\pm\,63.53)$} & {\scriptsize $(\pm\,42.90)$} & {\scriptsize $(\pm\,19.20)$} \\
            \multirow{2}{*}{P-env-\textcircled{1}-r} & 45.79 & 53.65 & \underline{38.27} & 44.77 & \textbf{25.68} \\
                & {\scriptsize $(\pm\,39.02)$} & {\scriptsize $(\pm\,31.85)$} & {\scriptsize $(\pm\,31.30)$} & {\scriptsize $(\pm\,38.28)$} & {\scriptsize $(\pm\,24.00)$} \\
            \multirow{2}{*}{P-env-\textcircled{2}-f} & \textbf{51.36} & \underline{57.10} & 98.36 & 71.73 & 78.21 \\
                & {\scriptsize $(\pm\,41.02)$} & {\scriptsize $(\pm\,34.61)$} & {\scriptsize $(\pm\,50.39)$} & {\scriptsize $(\pm\,69.44)$} & {\scriptsize $(\pm\,58.12)$} \\
            \multirow{2}{*}{P-env-\textcircled{2}-r} & \underline{33.86} & 58.25 & 46.33 & 39.56 & \textbf{19.25} \\
                & {\scriptsize $(\pm\,27.79)$} & {\scriptsize $(\pm\,37.64)$} & {\scriptsize $(\pm\,31.01)$} & {\scriptsize $(\pm\,24.82)$} & {\scriptsize $(\pm\,18.76)$} \\
            \midrule
            \multirow{2}{*}{Q-env-\textcircled{1}-f} & \textbf{22.84} & 24.07 & 24.50 & 23.69 & \underline{22.97} \\
                & {\scriptsize $(\pm\,19.79)$} & {\scriptsize $(\pm\,14.04)$} & {\scriptsize $(\pm\,14.08)$} & {\scriptsize $(\pm\,10.90)$} & {\scriptsize $(\pm\,11.69)$} \\
            \multirow{2}{*}{Q-env-\textcircled{1}-r} & 8.22 & \underline{7.35} & 8.05 & 8.03 & \textbf{7.10} \\
                & {\scriptsize $(\pm\,9.03)$} & {\scriptsize $(\pm\,8.70)$} & {\scriptsize $(\pm\,8.98)$} & {\scriptsize $(\pm\,8.26)$} & {\scriptsize $(\pm\,7.54)$} \\
            \multirow{2}{*}{Q-env-\textcircled{2}-f} & \underline{31.57} & 33.19 & 32.17 & 31.89 & \textbf{30.93} \\
                & {\scriptsize $(\pm\,24.73)$} & {\scriptsize $(\pm\,20.04)$} & {\scriptsize $(\pm\,19.37)$} & {\scriptsize $(\pm\,19.47)$} & {\scriptsize $(\pm\,19.55)$} \\
            \multirow{2}{*}{Q-env-\textcircled{2}-r} & 16.53 & 14.92 & \textbf{12.38} & 12.93 & \underline{12.90} \\
                & {\scriptsize $(\pm\,12.86)$} & {\scriptsize $(\pm\,11.30)$} & {\scriptsize $(\pm\,11.03)$} & {\scriptsize $(\pm\,11.07)$} & {\scriptsize $(\pm\,10.28)$} \\
            \midrule
            \multirow{2}{*}{H-traj} & 1390.56 & 2235.64 & 1971.39 & \underline{848.01} & \textbf{844.38} \\
                & {\scriptsize $(\pm\,1125.44)$} & {\scriptsize $(\pm\,1918.61)$} & {\scriptsize $(\pm\,814.74)$} & {\scriptsize $(\pm\,673.42)$} & {\scriptsize $(\pm\,635.13)$} \\
    }
\end{resulttable}

\newpage

\paragraph{Pointmaze (Tables~\ref{tab:results-bcq}--\ref{tab:results-plasp}).} RCCRU shows a broad policy-alignment advantage across base offline RL algorithms. Compared with Finetuning, it achieves smaller policy distances in nine of the ten algorithm–setting combinations, including all five algorithms on \mbox{P-env-\textcircled{1}}. Its auditing gaps are also reduced under BEAR, IQL, and TD3+BC across both unlearning requests, with particularly clear improvements under TD3+BC. The advantage generally extends to rollout-level approximation: RCCRU obtains smaller rollout gaps than Finetuning in 13 of the 20 algorithm–setting–environment combinations, with improvements distributed across both forget and retain environments.

\begin{resulttable}{BEAR results on Pointmaze and Half-Cheetah.}{tab:results-bear}
    \renewcommand{\arraystretch}{1.44}
    \resultpanel{Policy alignment distance (95\% CI)}{
            \multirow{2}{*}{P-env-\textcircled{1}} & 3.08 & 3.11 & 2.76 & \underline{2.35} & \textbf{2.16} \\
                & {\scriptsize [2.80, 3.41]} & {\scriptsize [2.85, 3.44]} & {\scriptsize [2.56, 2.99]} & {\scriptsize [2.05, 2.65]} & {\scriptsize [1.88, 2.50]} \\
            \multirow{2}{*}{P-env-\textcircled{2}} & 13.96 & 14.07 & 13.65 & \underline{13.48} & \textbf{13.38} \\
                & {\scriptsize [10.60, 17.17]} & {\scriptsize [10.72, 17.29]} & {\scriptsize [10.54, 16.76]} & {\scriptsize [10.26, 16.69]} & {\scriptsize [10.19, 16.54]} \\
            \midrule
            \multirow{2}{*}{H-traj} & \underline{29.33} & 41.38 & 51.44 & \textbf{29.17} & 38.66 \\
                & {\scriptsize [20.37, 38.29]} & {\scriptsize [33.79, 48.98]} & {\scriptsize [25.66, 82.62]} & {\scriptsize [20.42, 37.91]} & {\scriptsize [30.96, 49.92]} \\
    }
    \resultpanel{ORLAuditor success rate gap (95\% CI)}{
            \multirow{2}{*}{P-env-\textcircled{1}} & 0.37 & 0.40 & 0.35 & \underline{0.30} & \textbf{0.27} \\
                & {\scriptsize [0.32, 0.42]} & {\scriptsize [0.34, 0.46]} & {\scriptsize [0.25, 0.44]} & {\scriptsize [0.20, 0.39]} & {\scriptsize [0.20, 0.35]} \\
            \multirow{2}{*}{P-env-\textcircled{2}} & 8.23 & 8.80 & 6.85 & \underline{6.14} & \textbf{5.65} \\
                & {\scriptsize [7.38, 8.81]} & {\scriptsize [7.77, 9.72]} & {\scriptsize [5.73, 7.63]} & {\scriptsize [5.65, 6.57]} & {\scriptsize [4.97, 6.10]} \\
            \midrule
            \multirow{2}{*}{H-traj} & \textbf{1.35} & 2.05 & 2.80 & 2.25 & \underline{1.40} \\
                & {\scriptsize [0.40, 2.40]} & {\scriptsize [1.25, 3.10]} & {\scriptsize [0.80, 5.85]} & {\scriptsize [1.20, 3.60]} & {\scriptsize [0.45, 2.85]} \\
    }
    \resultpanel{Rollout gap (mean and standard deviation)}{
            \multirow{2}{*}{P-env-\textcircled{1}-f} & \underline{21.51} & \textbf{20.05} & 26.30 & 35.62 & 29.58 \\
                & {\scriptsize $(\pm\,18.67)$} & {\scriptsize $(\pm\,11.91)$} & {\scriptsize $(\pm\,13.15)$} & {\scriptsize $(\pm\,28.09)$} & {\scriptsize $(\pm\,16.44)$} \\
            \multirow{2}{*}{P-env-\textcircled{1}-r} & 13.06 & 26.07 & \textbf{9.00} & \underline{9.77} & 11.19 \\
                & {\scriptsize $(\pm\,11.01)$} & {\scriptsize $(\pm\,34.38)$} & {\scriptsize $(\pm\,6.70)$} & {\scriptsize $(\pm\,7.93)$} & {\scriptsize $(\pm\,9.05)$} \\
            \multirow{2}{*}{P-env-\textcircled{2}-f} & 161.00 & \underline{156.51} & 165.81 & \textbf{154.48} & 169.46 \\
                & {\scriptsize $(\pm\,37.22)$} & {\scriptsize $(\pm\,31.79)$} & {\scriptsize $(\pm\,38.15)$} & {\scriptsize $(\pm\,43.13)$} & {\scriptsize $(\pm\,30.71)$} \\
            \multirow{2}{*}{P-env-\textcircled{2}-r} & 21.08 & 23.13 & \underline{21.02} & 27.62 & \textbf{16.83} \\
                & {\scriptsize $(\pm\,14.11)$} & {\scriptsize $(\pm\,23.25)$} & {\scriptsize $(\pm\,17.56)$} & {\scriptsize $(\pm\,16.88)$} & {\scriptsize $(\pm\,15.67)$} \\
            \midrule
            \multirow{2}{*}{H-traj} & \underline{715.56} & \textbf{676.77} & 2722.77 & 1713.59 & 911.69 \\
                & {\scriptsize $(\pm\,557.87)$} & {\scriptsize $(\pm\,592.70)$} & {\scriptsize $(\pm\,2764.13)$} & {\scriptsize $(\pm\,685.13)$} & {\scriptsize $(\pm\,652.46)$} \\
    }
\end{resulttable}

\clearpage

\paragraph{Quad-X (Tables~\ref{tab:results-bcq}, \ref{tab:results-iql}, and~\ref{tab:results-td3bc}).} The policy-alignment improvement is particularly pronounced under TD3+BC: RCCRU reduces the distance from 365.16 to 77.66 on \mbox{Q-env-\textcircled{1}} and from 301.66 to 84.25 on \mbox{Q-env-\textcircled{2}}. This improvement is also reflected in auditing, where the corresponding gaps decrease from 7.17 to 6.03 and from 6.83 to 3.58, respectively. RCCRU additionally achieves the smallest auditing gaps under BCQ for both unlearning requests.

\begin{resulttable}{IQL results on all five tasks.}{tab:results-iql}
    \renewcommand{\arraystretch}{1.0}
    \resultpanel{Policy alignment distance (95\% CI)}{
            \multirow{2}{*}{P-env-\textcircled{1}} & 1.91 & 1.77 & 1.46 & \underline{1.33} & \textbf{1.28} \\
                & {\scriptsize [1.61, 2.18]} & {\scriptsize [1.55, 1.94]} & {\scriptsize [1.17, 1.76]} & {\scriptsize [1.09, 1.63]} & {\scriptsize [1.02, 1.62]} \\
            \multirow{2}{*}{P-env-\textcircled{2}} & \textbf{1.45} & \underline{1.46} & 1.47 & 1.92 & 1.96 \\
                & {\scriptsize [1.25, 1.68]} & {\scriptsize [1.30, 1.61]} & {\scriptsize [1.27, 1.75]} & {\scriptsize [1.55, 2.34]} & {\scriptsize [1.61, 2.30]} \\
            \midrule
            \multirow{2}{*}{Q-env-\textcircled{1}} & 4.74 & 5.31 & \underline{4.18} & \textbf{4.07} & 4.21 \\
                & {\scriptsize [2.98, 7.90]} & {\scriptsize [3.46, 7.59]} & {\scriptsize [3.25, 5.11]} & {\scriptsize [3.10, 5.30]} & {\scriptsize [3.22, 5.75]} \\
            \multirow{2}{*}{Q-env-\textcircled{2}} & 5.98 & 5.22 & \textbf{5.07} & 5.34 & \underline{5.18} \\
                & {\scriptsize [4.74, 7.17]} & {\scriptsize [4.68, 5.83]} & {\scriptsize [4.61, 5.39]} & {\scriptsize [4.61, 6.12]} & {\scriptsize [4.25, 6.11]} \\
            \midrule
            \multirow{2}{*}{H-traj} & 32.76 & \underline{30.65} & \textbf{30.25} & 34.34 & 37.80 \\
                & {\scriptsize [12.97, 53.80]} & {\scriptsize [11.64, 52.77]} & {\scriptsize [9.86, 53.72]} & {\scriptsize [11.84, 59.55]} & {\scriptsize [14.70, 61.06]} \\
    }
    \resultpanel{ORLAuditor success rate gap (95\% CI)}{
            \multirow{2}{*}{P-env-\textcircled{1}} & \textbf{5.01} & 5.15 & 5.15 & 5.34 & \underline{5.04} \\
                & {\scriptsize [4.57, 5.46]} & {\scriptsize [4.27, 5.73]} & {\scriptsize [4.11, 6.17]} & {\scriptsize [4.00, 6.20]} & {\scriptsize [3.78, 6.00]} \\
            \multirow{2}{*}{P-env-\textcircled{2}} & 5.52 & 5.73 & 6.07 & \underline{5.50} & \textbf{5.05} \\
                & {\scriptsize [4.04, 6.73]} & {\scriptsize [4.76, 6.75]} & {\scriptsize [5.26, 6.94]} & {\scriptsize [4.06, 6.92]} & {\scriptsize [3.91, 6.50]} \\
            \midrule
            \multirow{2}{*}{Q-env-\textcircled{1}} & 1.07 & \underline{0.71} & 0.99 & \textbf{0.64} & 0.85 \\
                & {\scriptsize [0.79, 1.32]} & {\scriptsize [0.27, 1.18]} & {\scriptsize [0.40, 1.58]} & {\scriptsize [0.38, 1.04]} & {\scriptsize [0.46, 1.29]} \\
            \multirow{2}{*}{Q-env-\textcircled{2}} & 2.74 & 2.00 & \textbf{1.48} & \underline{1.67} & 1.70 \\
                & {\scriptsize [1.81, 3.67]} & {\scriptsize [1.49, 2.53]} & {\scriptsize [0.68, 2.44]} & {\scriptsize [0.83, 2.66]} & {\scriptsize [0.89, 2.79]} \\
            \midrule
            \multirow{2}{*}{H-traj} & \underline{1.15} & 8.55 & 3.00 & 1.25 & \textbf{0.90} \\
                & {\scriptsize [0.00, 2.65]} & {\scriptsize [0.00, 22.15]} & {\scriptsize [0.00, 8.40]} & {\scriptsize [0.00, 3.45]} & {\scriptsize [0.00, 2.00]} \\
    }
    \resultpanel{Rollout gap (mean and standard deviation)}{
            \multirow{2}{*}{P-env-\textcircled{1}-f} & 49.63 & 57.47 & 40.20 & \underline{29.15} & \textbf{14.98} \\
                & {\scriptsize $(\pm\,37.68)$} & {\scriptsize $(\pm\,35.21)$} & {\scriptsize $(\pm\,23.42)$} & {\scriptsize $(\pm\,16.50)$} & {\scriptsize $(\pm\,15.83)$} \\
            \multirow{2}{*}{P-env-\textcircled{1}-r} & \underline{28.21} & 29.25 & 36.04 & 31.46 & \textbf{22.73} \\
                & {\scriptsize $(\pm\,21.36)$} & {\scriptsize $(\pm\,34.09)$} & {\scriptsize $(\pm\,27.14)$} & {\scriptsize $(\pm\,21.29)$} & {\scriptsize $(\pm\,15.83)$} \\
            \multirow{2}{*}{P-env-\textcircled{2}-f} & \underline{53.40} & 65.14 & 54.05 & 56.14 & \textbf{41.56} \\
                & {\scriptsize $(\pm\,37.52)$} & {\scriptsize $(\pm\,41.63)$} & {\scriptsize $(\pm\,48.73)$} & {\scriptsize $(\pm\,34.38)$} & {\scriptsize $(\pm\,30.74)$} \\
            \multirow{2}{*}{P-env-\textcircled{2}-r} & 32.54 & 36.17 & \textbf{20.81} & \underline{32.06} & 42.81 \\
                & {\scriptsize $(\pm\,25.06)$} & {\scriptsize $(\pm\,24.58)$} & {\scriptsize $(\pm\,15.43)$} & {\scriptsize $(\pm\,26.28)$} & {\scriptsize $(\pm\,38.12)$} \\
            \midrule
            \multirow{2}{*}{Q-env-\textcircled{1}-f} & \textbf{30.88} & 37.18 & \underline{31.15} & 34.84 & 34.02 \\
                & {\scriptsize $(\pm\,14.12)$} & {\scriptsize $(\pm\,21.65)$} & {\scriptsize $(\pm\,14.61)$} & {\scriptsize $(\pm\,11.58)$} & {\scriptsize $(\pm\,20.19)$} \\
            \multirow{2}{*}{Q-env-\textcircled{1}-r} & 25.31 & 22.94 & \textbf{21.18} & 25.38 & \underline{21.40} \\
                & {\scriptsize $(\pm\,6.58)$} & {\scriptsize $(\pm\,12.63)$} & {\scriptsize $(\pm\,11.71)$} & {\scriptsize $(\pm\,11.68)$} & {\scriptsize $(\pm\,11.85)$} \\
            \multirow{2}{*}{Q-env-\textcircled{2}-f} & 32.01 & 27.08 & 34.73 & \underline{26.00} & \textbf{24.18} \\
                & {\scriptsize $(\pm\,24.70)$} & {\scriptsize $(\pm\,20.07)$} & {\scriptsize $(\pm\,23.83)$} & {\scriptsize $(\pm\,13.54)$} & {\scriptsize $(\pm\,17.51)$} \\
            \multirow{2}{*}{Q-env-\textcircled{2}-r} & 30.33 & \underline{25.79} & 29.71 & \textbf{22.22} & 25.94 \\
                & {\scriptsize $(\pm\,18.18)$} & {\scriptsize $(\pm\,14.43)$} & {\scriptsize $(\pm\,20.23)$} & {\scriptsize $(\pm\,13.70)$} & {\scriptsize $(\pm\,15.11)$} \\
            \midrule
            \multirow{2}{*}{H-traj} & \textbf{1120.83} & 1396.89 & 1392.81 & 2145.98 & \underline{1316.58} \\
                & {\scriptsize $(\pm\,1423.75)$} & {\scriptsize $(\pm\,1424.61)$} & {\scriptsize $(\pm\,1589.03)$} & {\scriptsize $(\pm\,2365.17)$} & {\scriptsize $(\pm\,1330.17)$} \\
    }
\end{resulttable}

\newpage

The rollout results show improvements under BCQ, IQL, and TD3+BC, yielding smaller gaps than Finetuning in 10 of the 12 combinations. RCCRU reduces all four rollout gaps under BCQ and three of four gaps under both IQL and TD3+BC. Under TD3+BC, the gap decreases from 27.04 to 17.91 in the Q-env-\textcircled{1} forget environment and from 23.18 to 7.36 in the Q-env-\textcircled{2} retain environments.

\begin{resulttable}{TD3+BC results on Pointmaze and Quad-X.}{tab:results-td3bc}
    \renewcommand{\arraystretch}{1.25}
    \resultpanel{Policy alignment distance (95\% CI)}{
            \multirow{2}{*}{P-env-\textcircled{1}} & 1.41 & 1.49 & 1.33 & \underline{1.06} & \textbf{0.88} \\
                & {\scriptsize [1.19, 1.61]} & {\scriptsize [1.33, 1.63]} & {\scriptsize [1.16, 1.48]} & {\scriptsize [0.88, 1.19]} & {\scriptsize [0.74, 1.05]} \\
            \multirow{2}{*}{P-env-\textcircled{2}} & \underline{7.67} & 7.80 & 7.70 & 7.89 & \textbf{6.96} \\
                & {\scriptsize [6.93, 8.61]} & {\scriptsize [6.97, 8.74]} & {\scriptsize [6.93, 8.57]} & {\scriptsize [6.94, 8.95]} & {\scriptsize [5.67, 8.71]} \\
            \midrule
            \multirow{2}{*}{Q-env-\textcircled{1}} & 382.48 & 447.05 & 415.90 & \underline{365.16} & \textbf{77.66} \\
                & {\fontsize{6.4}{8}\selectfont [246.98,517.98]} & {\fontsize{6.4}{8}\selectfont [295.33,598.77]} & {\fontsize{6.4}{8}\selectfont [283.39,548.42]} & {\fontsize{6.4}{8}\selectfont [244.21,486.10]} & {\fontsize{6.4}{8}\selectfont [45.62,109.70]} \\
            \multirow{2}{*}{Q-env-\textcircled{2}} & 327.82 & 391.37 & 360.94 & \underline{301.66} & \textbf{84.25} \\
                & {\fontsize{6.4}{8}\selectfont [226.80,441.34]} & {\fontsize{6.4}{8}\selectfont [267.94,530.60]} & {\fontsize{6.4}{8}\selectfont [259.13,469.93]} & {\fontsize{6.4}{8}\selectfont [215.03,400.87]} & {\fontsize{6.4}{8}\selectfont [58.43,110.37]} \\
    }
    \resultpanel{ORLAuditor success rate gap (95\% CI)}{
            \multirow{2}{*}{P-env-\textcircled{1}} & 1.27 & \underline{1.10} & 1.44 & 1.59 & \textbf{0.69} \\
                & {\scriptsize [1.02, 1.56]} & {\scriptsize [0.87, 1.34]} & {\scriptsize [1.10, 1.79]} & {\scriptsize [1.31, 1.98]} & {\scriptsize [0.51, 0.87]} \\
            \multirow{2}{*}{P-env-\textcircled{2}} & 21.56 & 21.60 & 17.71 & \underline{15.33} & \textbf{4.87} \\
                & {\scriptsize [19.17, 23.93]} & {\scriptsize [19.62, 23.31]} & {\scriptsize [14.88, 20.04]} & {\scriptsize [12.71, 17.82]} & {\scriptsize [3.66, 6.13]} \\
            \midrule
            \multirow{2}{*}{Q-env-\textcircled{1}} & 6.83 & \underline{6.04} & 7.35 & 7.17 & \textbf{6.03} \\
                & {\scriptsize [2.91, 10.74]} & {\scriptsize [2.32, 9.76]} & {\scriptsize [3.45, 11.63]} & {\scriptsize [3.31, 11.04]} & {\scriptsize [4.16, 7.69]} \\
            \multirow{2}{*}{Q-env-\textcircled{2}} & \underline{5.46} & 7.05 & 5.99 & 6.83 & \textbf{3.58} \\
                & {\scriptsize [2.62, 9.01]} & {\scriptsize [5.07, 9.04]} & {\scriptsize [3.41, 8.62]} & {\scriptsize [3.93, 9.84]} & {\scriptsize [2.19, 4.88]} \\
    }
    \resultpanel{Rollout gap (mean and standard deviation)}{
            \multirow{2}{*}{P-env-\textcircled{1}-f} & 28.47 & 58.29 & \underline{28.25} & 32.31 & \textbf{25.58} \\
                & {\scriptsize $(\pm\,17.74)$} & {\scriptsize $(\pm\,13.28)$} & {\scriptsize $(\pm\,28.35)$} & {\scriptsize $(\pm\,18.88)$} & {\scriptsize $(\pm\,22.35)$} \\
            \multirow{2}{*}{P-env-\textcircled{1}-r} & \textbf{14.82} & 96.59 & 19.98 & \underline{17.13} & 20.19 \\
                & {\scriptsize $(\pm\,15.59)$} & {\scriptsize $(\pm\,87.52)$} & {\scriptsize $(\pm\,12.51)$} & {\scriptsize $(\pm\,7.95)$} & {\scriptsize $(\pm\,25.07)$} \\
            \multirow{2}{*}{P-env-\textcircled{2}-f} & \textbf{53.45} & \underline{54.39} & 69.67 & 85.25 & 75.33 \\
                & {\scriptsize $(\pm\,12.79)$} & {\scriptsize $(\pm\,13.42)$} & {\scriptsize $(\pm\,40.18)$} & {\scriptsize $(\pm\,33.04)$} & {\scriptsize $(\pm\,79.32)$} \\
            \multirow{2}{*}{P-env-\textcircled{2}-r} & 59.30 & \underline{45.31} & \textbf{38.40} & 46.85 & 71.09 \\
                & {\scriptsize $(\pm\,46.12)$} & {\scriptsize $(\pm\,36.14)$} & {\scriptsize $(\pm\,33.03)$} & {\scriptsize $(\pm\,44.68)$} & {\scriptsize $(\pm\,71.76)$} \\
            \midrule
            \multirow{2}{*}{Q-env-\textcircled{1}-f} & 28.71 & 23.19 & \underline{22.15} & 27.04 & \textbf{17.91} \\
                & {\scriptsize $(\pm\,25.16)$} & {\scriptsize $(\pm\,24.95)$} & {\scriptsize $(\pm\,21.25)$} & {\scriptsize $(\pm\,26.99)$} & {\scriptsize $(\pm\,18.42)$} \\
            \multirow{2}{*}{Q-env-\textcircled{1}-r} & 19.39 & 18.97 & 21.66 & \underline{17.34} & \textbf{17.31} \\
                & {\scriptsize $(\pm\,13.24)$} & {\scriptsize $(\pm\,10.94)$} & {\scriptsize $(\pm\,13.74)$} & {\scriptsize $(\pm\,12.79)$} & {\scriptsize $(\pm\,15.06)$} \\
            \multirow{2}{*}{Q-env-\textcircled{2}-f} & 38.36 & \textbf{25.15} & 30.86 & \underline{28.32} & 34.47 \\
                & {\scriptsize $(\pm\,27.19)$} & {\scriptsize $(\pm\,14.22)$} & {\scriptsize $(\pm\,21.25)$} & {\scriptsize $(\pm\,23.84)$} & {\scriptsize $(\pm\,27.55)$} \\
            \multirow{2}{*}{Q-env-\textcircled{2}-r} & 14.84 & \underline{11.70} & 16.94 & 23.18 & \textbf{7.36} \\
                & {\scriptsize $(\pm\,10.62)$} & {\scriptsize $(\pm\,13.27)$} & {\scriptsize $(\pm\,12.63)$} & {\scriptsize $(\pm\,14.48)$} & {\scriptsize $(\pm\,4.58)$} \\
    }
\end{resulttable}

\clearpage

\paragraph{Half-Cheetah (Tables~\ref{tab:results-bcq}--\ref{tab:results-iql} and~\ref{tab:results-plasp}).} Under randomly sampled trajectory removal, the advantage of RCCRU is more clearly reflected in privacy auditing and rollout approximation than in policy alignment. RCCRU reduces the Finetuning auditing gap under BEAR, IQL, and PLAS-P, while achieving smaller mean rollout gaps under all four base algorithms. This differs from the environment-level tasks, where the improvement is more directly reflected in policy alignment, and suggests that the effects of trajectory-level removal are better captured by auditing and rollout behavior in this setting.

\begin{resulttable}{PLAS-P results on Pointmaze and Half-Cheetah.}{tab:results-plasp}
    \renewcommand{\arraystretch}{1.28}
    \resultpanel{Policy alignment distance (95\% CI)}{
            \multirow{2}{*}{P-env-\textcircled{1}} & 4.45 & 4.49 & 4.71 & \underline{3.96} & \textbf{3.73} \\
                & {\scriptsize [1.84, 7.06]} & {\scriptsize [1.81, 7.18]} & {\scriptsize [1.78, 7.64]} & {\scriptsize [1.96, 5.96]} & {\scriptsize [1.89, 5.56]} \\
            \multirow{2}{*}{P-env-\textcircled{2}} & 4.33 & 4.68 & 3.87 & \underline{3.67} & \textbf{3.63} \\
                & {\scriptsize [2.63, 6.71]} & {\scriptsize [3.10, 6.50]} & {\scriptsize [2.50, 5.70]} & {\scriptsize [2.46, 4.87]} & {\scriptsize [2.81, 4.45]} \\
            \midrule
            \multirow{2}{*}{H-traj} & \textbf{806.74} & 810.29 & \underline{809.31} & 816.94 & 817.77 \\
                & {\fontsize{6.4}{8}\selectfont [51.26,2197.43]} & {\fontsize{6.4}{8}\selectfont [48.21,2215.17]} & {\fontsize{6.4}{8}\selectfont [51.48,2204.89]} & {\fontsize{6.4}{8}\selectfont [55.44,2214.02]} & {\fontsize{6.4}{8}\selectfont [45.42,2225.85]} \\
    }
    \resultpanel{ORLAuditor success rate gap (95\% CI)}{
            \multirow{2}{*}{P-env-\textcircled{1}} & 0.84 & \textbf{0.68} & 0.82 & \underline{0.78} & 0.83 \\
                & {\scriptsize [0.51, 1.15]} & {\scriptsize [0.44, 0.92]} & {\scriptsize [0.46, 1.22]} & {\scriptsize [0.36, 1.37]} & {\scriptsize [0.61, 1.12]} \\
            \multirow{2}{*}{P-env-\textcircled{2}} & 1.83 & \underline{1.80} & \textbf{1.78} & 2.21 & 2.20 \\
                & {\scriptsize [0.58, 3.72]} & {\scriptsize [0.75, 3.40]} & {\scriptsize [0.51, 3.60]} & {\scriptsize [0.73, 4.34]} & {\scriptsize [0.86, 3.99]} \\
            \midrule
            \multirow{2}{*}{H-traj} & 1.55 & 2.30 & \textbf{0.30} & 3.40 & \underline{0.90} \\
                & {\scriptsize [0.10, 3.35]} & {\scriptsize [0.10, 5.70]} & {\scriptsize [0.05, 0.55]} & {\scriptsize [0.30, 8.95]} & {\scriptsize [0.30, 1.55]} \\
    }
    \resultpanel{Rollout gap (mean and standard deviation)}{
            \multirow{2}{*}{P-env-\textcircled{1}-f} & 87.58 & 85.73 & 131.50 & \underline{68.27} & \textbf{45.76} \\
                & {\scriptsize $(\pm\,22.18)$} & {\scriptsize $(\pm\,44.19)$} & {\scriptsize $(\pm\,68.59)$} & {\scriptsize $(\pm\,61.57)$} & {\scriptsize $(\pm\,26.94)$} \\
            \multirow{2}{*}{P-env-\textcircled{1}-r} & \underline{75.80} & 81.14 & \textbf{74.30} & 108.40 & 76.06 \\
                & {\scriptsize $(\pm\,70.22)$} & {\scriptsize $(\pm\,74.01)$} & {\scriptsize $(\pm\,64.58)$} & {\scriptsize $(\pm\,71.87)$} & {\scriptsize $(\pm\,80.25)$} \\
            \multirow{2}{*}{P-env-\textcircled{2}-f} & \underline{123.95} & 169.85 & \textbf{122.78} & 128.81 & 140.77 \\
                & {\scriptsize $(\pm\,104.78)$} & {\scriptsize $(\pm\,108.77)$} & {\scriptsize $(\pm\,80.78)$} & {\scriptsize $(\pm\,98.39)$} & {\scriptsize $(\pm\,87.27)$} \\
            \multirow{2}{*}{P-env-\textcircled{2}-r} & \textbf{64.45} & 137.44 & \underline{76.28} & 107.59 & 93.87 \\
                & {\scriptsize $(\pm\,53.83)$} & {\scriptsize $(\pm\,83.02)$} & {\scriptsize $(\pm\,67.77)$} & {\scriptsize $(\pm\,74.72)$} & {\scriptsize $(\pm\,64.81)$} \\
            \midrule
            \multirow{2}{*}{H-traj} & \textbf{2062.42} & \underline{2646.17} & 3183.32 & 3936.18 & 3547.82 \\
                & {\scriptsize $(\pm\,2120.74)$} & {\scriptsize $(\pm\,2379.90)$} & {\scriptsize $(\pm\,2804.96)$} & {\scriptsize $(\pm\,3472.46)$} & {\scriptsize $(\pm\,3016.54)$} \\
    }
\end{resulttable}

\bigskip
Finally, the raw metric scales vary substantially across base algorithms, as illustrated by TD3+BC on Quad-X and PLAS-P on Half-Cheetah. This motivates the per-algorithm normalization used for the cross-algorithm policy-alignment and rollout results in the main text.

\newpage

\subsection{Statistical Tests for the Significance of Improvement}
\label{sec: statistical tests}
We conduct one-sided paired Wilcoxon signed-rank tests to examine whether RCCRU achieves smaller distances or gaps than Finetuning. Each RCCRU result is paired with the Finetuning result obtained under the identical seed and experimental configuration. Since all evaluated quantities measure discrepancies from the retrained reference and lower values indicate better approximation, the alternative hypothesis is defined as $G_\mathrm{RCCRU}<G_\mathrm{Finetune}$.

\begin{table}[H]
	\centering
	\small
	\begin{tabular}{lccc}
		\toprule
		Task\textbackslash{}Metric & \multicolumn{1}{c}{D} & \multicolumn{1}{c}{A} & \multicolumn{1}{c}{R} \\
		\midrule
		Pointmaze & 0.0002 & 0.0137 & 0.0282 \\
		\midrule
		Quad-X & 0.0009 & 0.1107 & 0.0386 \\
		\midrule
		Half-Cheetah & 0.9175 & 0.0620 & 0.1012 \\
		\bottomrule
	\end{tabular}%
	\caption{The $p$-value in each Wilcoxon signed-rank test. ``D'' denotes the policy alignment distance. ``A'' denotes the auditing gaps. ``R'' denotes the rollout gap.}
	\label{tab:signed test results}%
\end{table}%

As shown in Table \ref{tab:signed test results}, RCCRU yields statistically significant improvements over Finetuning on all three evaluation metrics in Pointmaze, and its policy-alignment and rollout improvements are also significant in Quad-X. In particular, policy distance exhibits significant reductions on both environment-level benchmarks, supporting the improved retraining approximation observed in the main results.

\subsection{Additional Results on Low-Divergence Tasks}

We extend H-traj with two additional Half-Cheetah tasks,
H-traj-Add-\textcircled{1} and H-traj-Add-\textcircled{2}, using trajectory	sampling ratios of [1.0, 0.9] and [0.9, 0.9], respectively. In each task, we randomly sample the trajectories to forget. As shown in Table~\ref{tab:app-low-divergence}, the relative ranking of	the methods varies across the three tasks. In this low-divergence setting, trajectories in $D_f$ differ with trajectories in $D_r$ only in the collection noise. Thus, the retained trajectories cover much of the same state-action space as the removed trajectories, so deletion induces only a small change in the	retrained policy. This leaves limited room for additional perturbations	to improve policy alignment over Finetuning. When the gains are this small, variation in which trajectories are sampled for removal is	enough to change the relative ranking of the methods.

\begin{table}[H]
	\centering
	\small{
		\setlength{\tabcolsep}{1mm}
		\begin{tabular}{@{}lccccc@{}}
			\toprule
			\multirow{2}{*}{Setting} &\multirow{2}{*}{$M_\mathrm{ori}$} & \multicolumn{3}{c}{With $D_f$ Access} & \multirow{2}{*}{\makecell[c]{RCCRU \\ (Ours)}} \\
			\cmidrule(lr){3-5}
			& & Rnd.Rew. & Neg.Rew. & TrajDeleter & \\
			\midrule
			H-traj  & 1.024 & \underline{1.021} & 1.173 & 1.139  & 1.112 \\
			 H-traj-Add-\textcircled{1} & 0.989 & \underline{0.951} & 1.179 & \textbf{0.906}  & 0.984 \\
			 H-traj-Add-\textcircled{2} & 1.063 & 1.021 & 1.077 & 1.206  & \textbf{0.995} \\
			\bottomrule
		\end{tabular}
	}
	\caption{Finetune-normalized policy distance on $D_f$ across H-traj and two additional Half-Cheetah tasks. Best results are in bold, second-best results are underlined.}
	\label{tab:app-low-divergence}
\end{table}

\clearpage

\subsection{Comparison with Simpler Perturbation Baselines}

We compare RCCRU with three baselines that perturb the original model before fine-tuning. \textit{Reset-last-layers}, adapted from the layer-resetting procedure of \citet{Goel2022}, reinitializes the last $k$ layers of $M_\mathrm{ori}$. \textit{Shrink and Perturb} scales the original parameters and adds noise \cite{Ash2020}. \textit{Noise Perturb} adds Gaussian noise to the original parameters. We evaluate BEAR, IQL, PLAS-P, and TD3+BC on Pointmaze and BCQ, IQL, and TD3+BC on Quad-X.

\begin{table}[H]
	\centering
	\small
	\setlength{\tabcolsep}{1mm}
	\begin{tabular}{@{}lcccc@{}}
		\toprule
		Setting & \makecell{RCCRU\\(Ours)} & \makecell{Reset\\-last-layers}
		& \makecell{Shrink and\\Perturb} & \makecell{Noise \\Perturb} \\
		\midrule
		P-env-\textcircled{1} & \textbf{0.913} & \underline{0.999} & 1.053 & 1.048 \\
		P-env-\textcircled{2} & \textbf{0.971} & \underline{0.989} & 1.002 & 1.042 \\
		\midrule
		Q-env-\textcircled{1} & \textbf{0.604} & \underline{0.651} & 0.863 & 0.946 \\
		Q-env-\textcircled{2} & \textbf{0.646} & \underline{0.743} & 0.965 & 1.002 \\
		\midrule
		Overall & \textbf{0.767} & \underline{0.832} & 0.968 & 1.009 \\
		\bottomrule
	\end{tabular}
	\caption{Finetune-normalized policy distance on $D_f$ across benchmarks.
		The lowest value in each row is in bold, and the second-lowest is underlined.}
	\label{tab:finetune-normalized-policy-distance-additional baselines}
\end{table}

Table~\ref{tab:finetune-normalized-policy-distance-additional baselines} shows that resetting the last layers is the strongest perturbation baseline overall. RCCRU achieves the lowest policy distance on both Pointmaze tasks, with a smaller lead over layer resetting on P-env-\textcircled{2} than on P-env-\textcircled{1}. RCCRU's overall advantage comes mainly from Quad-X, where it further reduces the policy distance on both tasks even though layer resetting already improves on finetuning.

\subsection{Effect of Phase Split}

\begin{figure}[H]
	\centering
	\includegraphics[width=\columnwidth]{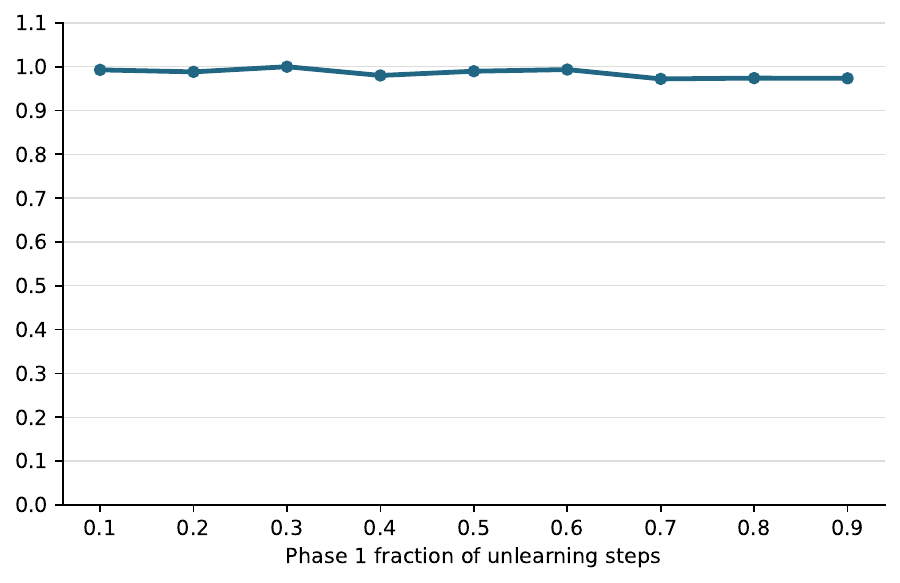}%
	\centering
	\caption{Effects of changing the phase split ratio in RCCRU, on evaluated policy distance in P-env-\textcircled{1}. Results are normalized by the performance of RCCRU's default implementation with 30\% of unlearning steps assigned to phase 1.}
	\label{fig: phase split effect 1}
\end{figure}

\begin{figure}[H]
	\centering
	\includegraphics[width=\columnwidth]{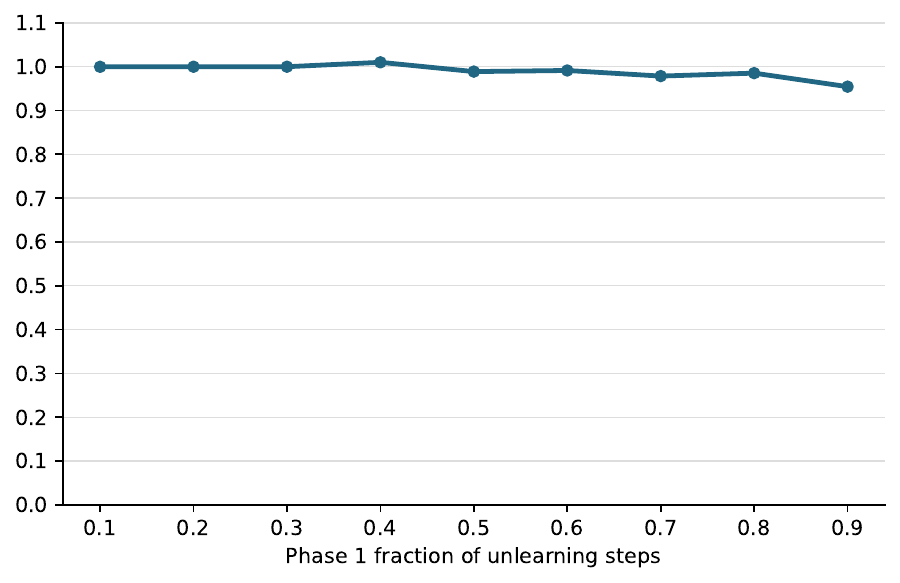}%
	\centering
	\caption{Effects of changing the phase split ratio in RCCRU, on evaluated policy distance in P-env-\textcircled{2}. Results are normalized by the performance of RCCRU's default implementation with 30\% of unlearning steps assigned to phase 1.}
	\label{fig: phase split effect 2}
\end{figure}

With a fixed unlearning budget, we vary the fraction $\alpha$ of steps allocated to critic correlation reduction and use the remaining steps for the original critic objective. Figures~\ref{fig: phase split effect 1} and~\ref{fig: phase split effect 2} report policy distances relative to the default split ($\alpha=0.3$). Across both tasks, changing the split has little effect on policy alignment. At larger $\alpha$, the distance levels off slightly below the default on P-env-\textcircled{1} and fluctuates on P-env-\textcircled{2}, reaching its minimum at the largest fraction tested. Interestingly, we find that the default choice (Phase 1 fraction = 30\%) of RCCRU does not show advantage compared to larger fractions in general. Still, it is adopted as a conservative choice in the main text, since we cannot determine the best possible split ratio prior to unlearning, especially when the forget-set is not available in our settings. 

\newpage

\clearpage

\section{Extended Related Work}\label{app:related}

Machine Unlearning aims to eliminate the influence of a specified subset of data, denoted as the forget-set $D_f$,  from a trained model while preserving the knowledge derived from the remaining data, denoted as the retain-set $D_r$. These sets partition the original dataset $D$, such that $D = D_f \cup D_r$ and $D_f \cap D_r = \emptyset$.

Existing machine unlearning methods can be broadly categorized into exact and approximate approaches. Exact unlearning \cite{Cao2015,Bourtoule2021} seeks to produce a model whose output distribution is equivalent to that obtained by retraining without $D_f$. Such methods can reduce the cost of processing deletion requests, but commonly require restrictive model forms, training-time data partitioning, or additional intermediate information. Their applicability is therefore limited for already-trained deep models that do not incorporate these mechanisms during original training.

Approximate unlearning relaxes exact equivalence and instead evaluates how closely the unlearned model approximates the retrained reference in terms of predictive utility, model behavior, and resistance to privacy attacks. Approximate methods can be further divided into certified and heuristic approaches. Certified unlearning \cite{Guo2020a,Chien2024,Chien2024a,Mu2025Rewind,waerebeke2026variancereduced} provides formal bounds on the discrepancy between the unlearned and retrained models, often by extending techniques related to differential privacy \cite{Dwork2014}. Although these methods offer theoretical guarantees, they generally rely on assumptions about the optimization procedure, model structure, or loss function that may not hold for complex deep-learning systems.

\newpage

Heuristic approximate unlearning is designed for settings in which full retraining is costly and the original training procedure cannot be modified retrospectively. Optimization-based methods update the trained model using an objective designed for unlearning. Examples include relabeling \cite{Graves2021,fan2024salun}, teacher--student training \cite{Chundawat2023}, and gated knowledge transfer \cite{Chundawat2023a}. SCRUB alternates between increasing disagreement with the original model on forget samples and preserving its predictions on retained samples \cite{Kurmanji2023}. Other methods temper output probabilities on forget samples \cite{Spartalis2025}, smooth the classifier near forget samples \cite{foster2025an}, or use information from retained samples to relabel forget samples \cite{He2025}. Most of these methods are developed for supervised prediction tasks, where unlearning objectives can be defined through sample-wise losses, labels, or class-level representations. These elements have no direct counterpart in offline reinforcement learning, where policy learning depends on temporally coupled transitions, bootstrapped value estimates, and continuous action optimization. Consequently, existing optimization-based unlearning methods cannot be directly transferred to the offline RL setting considered in this work.

\end{document}